\documentclass{article}
\usepackage{dp_technical_report}
\usepackage{amsmath,amssymb,mathtools}
\usepackage{amsthm}
\usepackage{subcaption}
\usepackage{placeins,needspace}
\usepackage{booktabs,array,tabularx,multirow}
\usepackage{enumitem}
\usepackage{hyperref}

\theoremstyle{plain}
\newtheorem{lemma}{Lemma}
\newtheorem{proposition}{Proposition}
\newtheorem{theorem}{Theorem}
\newtheorem{corollary}{Corollary}

\DeclareMathOperator*{\argmax}{arg\,max}
\DeclareMathOperator{\sd}{sd}
\DeclareMathOperator{\Cov}{Cov}
\DeclareMathOperator{\sym}{sym}
\DeclareMathOperator{\mean}{mean}

\title{DrTab: Adapting Tabular Foundation Models for General, Industrial, and Scientific Applications via Diagnosis, Revision, and Re-reading}
\author{DP Technology\thanks{\hyperref[sec:authors]{\strut\,\textcolor{blue!55!dpauthorink}{Full author list and contributions}}}}
\date{}
\AtBeginDocument{\hypersetup{
  pdftitle={DrTab: Adapting Tabular Foundation Models for General, Industrial, and Scientific Applications via Diagnosis, Revision, and Re-reading},
  pdfauthor={DP Technology},pdfsubject={Technical Report}}}

\newcommand{\twolinesubsection}[2]{\subsection[#1 #2]{#1\hfill\break #2}}

\begin{document}

\maketitle
\vspace{-1.0em}

\begin{abstract}
Across science and industry, many research teams record experimental conditions and outcomes in tables, yet developing a reliable predictive model for each new task often requires specialized machine learning expertise and computational resources. Through in-context learning (ICL), a single pretrained tabular foundation model (TFM) can combine existing domain representations with limited experimental observations to make predictions across tasks. Because the benefits of fine-tuning vary across tasks, reliable adaptation hinges on determining from the training table alone whether parameter updates will further improve predictions on unseen samples. We find that in ICL, each row's label serves both as a target for that row and as context for predicting other rows. Label noise can affect the gradient in opposite directions through these two pathways, systematically biasing estimates of adaptation gains based on training gradients. Conventional held-out validation separates evaluation from parameter updates, but excluding validation rows at inference reduces the available context. To address this challenge, we introduce \textbf{DrTab}, a diagnosable approach to task-time adaptation. Blinded diagnosis separates parameter updates from the judgement of their effect, estimating risk improvement without bias and without discarding usable rows, and reporting a calibrated evidence score. Evidence-paced revision uses the full-table blinded trajectory to control update depth and stopping time, or to revert to the frozen model. Consensus re-reading attaches the independently blind-tested low-rank adapters to the complete context for joint inference, closing the context gap between subset-level testing and full-table deployment. Theoretically, we provide rigorous support for adaptive diagnosis; further, under local smoothness, bounded loss and a context-stability condition, we establish a lower bound on the improvement of the full-context deployment objective that is determined by observable blinded evidence, and show that the stopping time approaches the ideal optimum. Across 94 general tabular benchmarks and five heterogeneous TFM backbones (TabICLv2, LimiX-2M, TabPFN-v2, TabFM, and TabSwift), DrTab consistently improves over frozen backbones---raising Elo and ranking on each TabArena-v0.1 board for every backbone and outperforming matched fine-tuning baselines on every backbone---while its blinded evidence score reliably predicts per-task adaptation gains (Spearman $\rho = 0.65$--$0.71$) and guards against distribution shift; coupled with domain representations across 39 industrial and scientific benchmarks spanning metallurgy, closed-loop reaction condition optimization, drug discovery, molecular quantum-chemical properties, protein engineering, and inorganic crystals, DrTab achieves the best mean rank in both process optimization and MoleculeNet among methods with complete task coverage. DrTab lowers the barrier to predictive modeling across disciplines by enabling research teams to reuse a single TFM that determines when and how far to adapt based on domain representations and limited experimental observations.

\vspace{0.1em}
\field{Date}{December 2026}
\end{abstract}

\newpage
\begin{figure}[t]
    \centering
    \includegraphics[width=\linewidth]{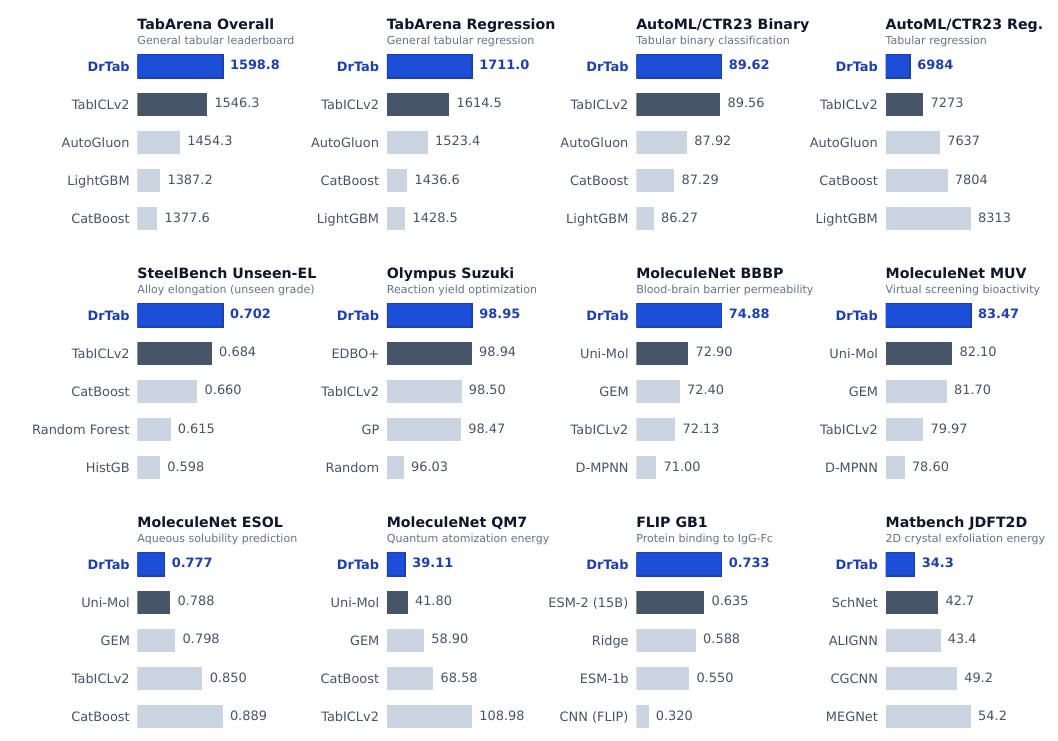}
    \vspace{-4pt}
    \caption{\textbf{DrTab at a glance.} Twelve benchmarks across general tabular learning, industry, and science. Blue denotes DrTab. TabICLv2 denotes the frozen baseline. Each panel uses a task-specific axis range. Full results appear in Tables~\ref{tab:main_performance_task}--\ref{tab:crystals}.}
    \label{fig:front_overview}
\end{figure}

\clubpenalty=10000
\widowpenalty=10000
\section{Introduction}\label{sec:intro}

Large-scale pretraining enables foundation models to transfer knowledge across tasks.
In scientific research and industrial development, obtaining a single high-quality observation may require days or weeks of experimentation, costly first-principles calculations, or repeated production trials.
Despite the availability of pretrained models for molecules, proteins, crystals, and materials, researchers working with a new experimental system often have to engineer features, select a model, and train it on just tens to hundreds of observations.
Across these disciplines, experimental records share a common tabular structure.
Materials scientists pair alloy compositions and heat treatments with measured mechanical properties, while chemists record reaction yields for different combinations of reagents and process conditions.
The same structure captures relationships between molecular structure and properties, protein variants and fitness, or equipment operating conditions and product quality.
Many research groups have such tables, yet developing a reliable predictive model for each one requires specialized machine learning expertise and computational resources.
\emph{How can foundation models draw on existing domain knowledge to adapt reliably to new scientific and industrial tasks when observations are scarce, heterogeneous, and noisy?}

Tabular foundation models (TFMs) provide a common way to incorporate existing knowledge across domains.
Researchers can combine structural representations extracted by domain models with physical descriptors and experimental conditions as input features, using the corresponding measurements as prediction targets.
Through pretraining across tasks, TFMs learn transferable prediction algorithms that they apply through in-context learning (ICL), using labeled training rows as context to predict outcomes for new samples~\citep{muller2021transformers,hollmann2022tabpfn,hollmann2025accurate,qu2025tabicl}.
The pretrained prior may capture only part of the relationship relevant to a particular experimental system.
For example, the relationship between alloy composition and mechanical properties can vary with heat treatment.
Recent work has explored task-time fine-tuning to exploit the supervision available in the training table~\citep{thomas2024retrieval,rubachev2025finetuning}.
Fine-tuning can substantially reduce prediction error on some tasks, yet it can also impair generalization when samples are scarce, labels are noisy, or the data distribution shifts~\citep{rubachev2025finetuning}.
\emph{Can a model use the training table alone to determine whether the task warrants adaptation, when to stop updating, and when to retain the frozen model's predictions?}

ICL introduces a tension between two requirements.
Evaluating an update requires observations independent of that update, yet each observation may also provide useful context for predicting new outcomes.
Conventional validation selects a stopping step on a held-out subset, making the decision sensitive to a single split.
Excluding those rows at inference also reduces the context available to the model.
An alternative is to use training gradients to decide whether to continue updating~\citep{mahsereci2017,forouzesh2021}.
In ICL, the label of a training row plays two roles.
It supplies the target for the loss when the row serves as a query and informs predictions for other rows when it serves as context.
Label noise thus enters the gradient through two pathways whose contributions can have opposite signs.
We call this phenomenon \emph{query--context interference}.
For a linear readout with squared loss, we show that gradient energy counts noise as part of the transferable update signal, whereas cross-fold gradient agreement underestimates this signal when interference induces negative covariance between folds.
Reliable adaptation calls for separating the rows that guide each update from those that evaluate it while retaining the full training table at inference.

We implement this separation through \emph{blinded evaluation}.
For each update, we exclude the randomly held-out evaluation rows from both the query loss and the context used to compute the update.
For independent and identically distributed observations, we show that the mean loss reduction on these rows at any prespecified step is an unbiased estimate of the reduction in out-of-sample risk when the remaining rows serve as context.
Under local smoothness, a first-order blinded estimate quantifies the potential gain along a candidate direction before any parameters are updated.
For multi-step adaptation with bounded per-row loss changes, the selected step achieves nearly the largest risk reduction among the evaluated steps under the respective subset contexts.
When the loss is convex in the predictions, the folds have equal weight, and a context-stability condition holds, we further derive a lower bound on the reduction in deployment risk with the full training table as context.
In multiclass classification and regression experiments using test gradients as a reference, gradient energy exhibits positive bias and cross-fold gradient agreement exhibits negative bias, while the bias of the blinded estimate is close to zero.
Even before the first update, the evidence score obtained by evaluating a candidate direction predicts how tasks rank by their eventual adaptation gains, whereas training gradient energy shows little association with those gains.

Building on this analysis, we introduce \textbf{DrTab} (\emph{Diagnose, Revise, and Re-read the Table}), a task-time adaptation method for TFMs that applies across backbone architectures. DrTab freezes the pretrained backbone and updates only low-rank adapters. \textbf{Diagnose} quantifies the potential benefit of adaptation on the current task. Before the first update, DrTab estimates whether a step in a candidate direction would reduce prediction loss. During adaptation, DrTab rotates the held-out evaluation rows and compares the adapted and frozen models on each row under the same context. The mean loss reduction measures the gain from adaptation, while the evidence score quantifies the magnitude of this gain relative to the variability across observations. \textbf{Revise} uses the trajectory of blinded gains across the table to control the extent of adaptation. When the mean loss reduction fails to improve for several consecutive steps, DrTab stops updating and restores the adapter parameters from the step with the largest blinded gain. It retains the frozen model if no step improves on it or if the evidence falls below the threshold under the conservative rule. \textbf{Re-read} restores the full context at inference so that observations used to evaluate updates can also inform predictions for new samples. DrTab applies each retained adapter separately to the frozen backbone, lets each read the complete training table, and averages their predictions to reduce sensitivity to any single split.

Figure~\ref{fig:front_overview} summarizes the results on twelve representative benchmarks.
We evaluate DrTab on 94 general tabular datasets with five heterogeneous backbones, including TabICLv2~\citep{qu2026tabiclv2}, LimiX-2M~\citep{zhang2025limix,wang2026limix2m}, TabPFN-v2~\citep{hollmann2025accurate}, TabFM~\citep{kong2026tabfm}, and TabSwift~\citep{liu2026tabswift}.
For each backbone, DrTab improves both Elo and rank on all four TabArena-v0.1 leaderboards, increases binary classification AUC, and reduces regression RMSE in the combined evaluation on AutoML Subset and OpenML-CTR23.
Ablations show that both selecting the update step through blinded evaluation across the full table and using consensus re-reading at inference increase average adaptation gains.
Gains concentrate on low-noise tasks, particularly those for which the input features explain residual errors of the frozen model.
The Spearman rank correlation between the blinded evidence score at the selected step and the test gain is $0.65$ for TabICLv2 and $0.71$ for TabSwift.
Across tasks, the two backbones' gains have rank correlations of $0.65$ for binary classification and $0.73$ for regression.
Tasks that benefit substantially from adaptation on one backbone thus tend to benefit on the other as well.
Across 52 scientific tasks and endpoints with shifts in molecular scaffolds or material compositions, the conservative rule accepts updates in 9 cases and retains the frozen model in the rest.
We also combine DrTab with domain representations on 39 tasks spanning six areas of science and industry, covering metallurgy, \emph{in silico} closed-loop reaction condition optimization, drug discovery, molecular quantum-chemical properties, protein engineering, and inorganic crystalline materials (Section~\ref{sec:ai4sci}).
On both the process optimization and MoleculeNet benchmarks, DrTab achieves the best mean rank among methods evaluated on every task in the respective suite.
These results suggest that researchers can reuse existing domain representations within a common modeling workflow and use limited experimental observations to decide when to rely on the pretrained prior, when to adapt, and how far to adapt.


\section{Related Work}\label{sec:related}

\textbf{Tabular foundation models.} TabPFN \citep{hollmann2022tabpfn} pretrains a Transformer on a synthetic prior and performs small-table classification by in-context learning; TabPFN v2 \citep{hollmann2025accurate}, TabICL \citep{qu2025tabicl} together with TabICLv2 \citep{qu2026tabiclv2}, TabDPT \citep{ma2026tabdpt}, LimiX and LimiX-2M \citep{zhang2025limix,wang2026limix2m}, TabFM \citep{kong2026tabfm}, and TabSwift \citep{liu2026tabswift} extend the paradigm to larger tables, broader priors, and regression, and the evaluation of TabArena \citep{erickson2026tabarena} shows that they have become strong baselines for tabular prediction. These models keep their parameters frozen at inference. We examine the boundary and the diagnosability of task-time adaptation built on top of them, using a single training table, and test the regularity we obtain for consistency across five heterogeneous backbones.

\textbf{Adapting tabular foundation models.} Prior work exploits downstream data by supervised fine-tuning of all or part of the parameters (the official TabICL fine-tuning pipeline; \citealp{rubachev2025finetuning}; Real-TabPFN), by learning in-context prompts (TuneTables, \citealp{feuer2024tunetables}), by retrieving local contexts and fine-tuning on them (LoCalPFN, \citealp{thomas2024retrieval}), or by training experts per cluster (MixturePFN, \citealp{xu2025mixture}). These methods generally use a held-out validation set for early stopping and model selection. Our analysis shows that held-out validation in in-context learning incurs two costs at once, a reduction of context and a high variance from a single fold; we leave the backbone unchanged and ask, under the same adapter and the same budget, how full-table blinded assessment can replace held-out validation.

\textbf{Sample splitting, validation-free early stopping and honest estimation.} The idea that selection and evaluation should use different samples appears in cross-validation \citep{stone1974}, in the cross-fitting of double machine learning \citep{chernozhukov2018}, in honest trees \citep{wager2018}, and in CV+ and Jackknife+, which retain the fold models and aggregate their predictions \citep{barber2021}. Another line dispenses with a validation set and decides when to stop directly from training-gradient statistics or from differences between per-batch gradients \citep{mahsereci2017,forouzesh2021,jamshidi2025gradstop}, an approach whose validity rests on the independence of per-sample gradients. In-context learning adds a third identity to every row, namely context, so that neither reusing in-table gradient statistics nor a plain training/validation split preserves unbiasedness and context completeness at the same time. We give a signed analytical characterization of this interference and use honest splitting to monitor and regulate the entire adaptation trajectory.

\section{Preliminaries}\label{sec:prelim}

\subsection{Tabular In-Context Learning and Deployment Risk}\label{sec:deploy-risk}

Consider a supervised tabular prediction task, with a data distribution $\mathcal{P}$ over $\mathcal{X}\times\mathcal{Y}$ and an evaluation loss $\ell$. At task time only a labelled training table $D=\{(x_i,y_i)\}_{i=1}^{N}\stackrel{\text{i.i.d.}}{\sim}\mathcal{P}$ is observed. A pretrained tabular foundation model implements a conditional predictive map $p_\phi(\cdot\mid x,C)$: given any context subset $C\subseteq D$ and a query $x\in\mathcal{X}$, a single forward computation returns a prediction for $y$, where $\phi\in\mathbb{R}^{d}$ denotes the attached lightweight task-adaptation parameters and $\phi=\phi_0$ corresponds to the frozen pretrained backbone.

For any fixed context $C\subseteq D$, write the out-of-sample conditional risk as
\[
R_C(\phi)=\mathbb{E}_{(x,y)\sim\mathcal{P}}\Big[\ell\big(p_\phi(\cdot\mid x,C),\,y\big)\;\Big|\;C\Big].
\]
At deployment the model takes the complete training table $D$ as context, so the goal of task-time adaptation is to find parameters $\phi$ \textbf{using $D$ alone} such that the \textbf{full-context deployment risk} $R_D(\phi)$ is lower than the frozen risk $R_D(\phi_0)$; when the task offers no transferable room for improvement, $\phi_0$ is retained.

\subsection{The Episodic Context--Query Objective}\label{sec:episodic}

The gradients required for adaptation can only be produced by labelled rows. Let $S\subseteq D$ be the rows used for training. If $S$ is used as context to predict rows of $S$, the labels of the query rows already sit in the context and the loss can be reduced trivially without any generalization. Existing fine-tuning pipelines therefore split $S$ into disjoint context and query, answer from the context, and update the parameters with the loss on the query rows. We abstract these practices into a single objective: let $\mathcal{Q}_S$ be a probability distribution over the set of partitions $\{(C,Q):C,Q\subseteq S,\ C\cap Q=\emptyset,\ C,Q\neq\emptyset\}$, and define the \textbf{episodic objective}
\begin{equation}
\hat J(\phi;S,\mathcal{Q}_S)=\mathbb{E}_{(C,Q)\sim\mathcal{Q}_S}\Big[\frac{1}{|Q|}\sum_{i\in Q}\ell\big(p_\phi(\cdot\mid x_i,C),\,y_i\big)\Big].
\label{eq:episodic}
\end{equation}
Drawing one partition $(C,Q)\sim\mathcal{Q}_S$ per step and differentiating the loss inside the bracket yields an unbiased estimate of $\nabla_\phi\hat J(\phi;S,\mathcal{Q}_S)$. Existing practice consists of special cases of \eqref{eq:episodic} for different choices of $\mathcal{Q}_S$: (i) \textbf{random splits}, where $\mathcal{Q}_S$ is uniform over partitions with a given context and query size, the regime of the supervised fine-tuning pipelines of TabPFN v2 and TabICL \citep{hollmann2025accurate,rubachev2025finetuning,qu2025tabicl}; (ii) \textbf{local splits}, where the query and its context are drawn from the same neighbourhood and $\mathcal{Q}_S$ is induced by nearest-neighbour retrieval in feature space (LoCalPFN, \citealp{thomas2024retrieval}); (iii) \textbf{$K$-fold splits}, which divide $S$ into disjoint parts $P_1,\dots,P_K$ ($K\geq2$) and let $\mathcal{Q}_S$ take $(S\setminus P_k,\,P_k)$ with probability $\omega_k=|P_k|/|S|$, in which case \eqref{eq:episodic} becomes
\[
\hat J_K(\phi;S)=\frac{1}{|S|}\sum_{k=1}^{K}\sum_{i\in P_k}\ell\big(p_\phi(\cdot\mid x_i,S\setminus P_k),\,y_i\big),
\]
so that every row serves as a query exactly once; and (iv) \textbf{single splits}, where $\mathcal{Q}_S$ degenerates to one fixed $(C,Q)$ and \eqref{eq:episodic} is the average loss over $Q$ with $C$ as context. For $K$-fold splits, let $k(i)$ be the fold containing row $i$, let $g_i(\phi)=\nabla_\phi\ell\big(p_\phi(\cdot\mid x_i,S\setminus P_{k(i)}),y_i\big)$ be the per-row gradient, and let $\bar g_k(\phi)=\frac{1}{|P_k|}\sum_{i\in P_k}g_i(\phi)$ be the mean gradient of fold $k$; then $\nabla_\phi\hat J_K=\sum_k\omega_k\bar g_k$.

\subsection{Held-Out Validation}\label{sec:holdout}

Existing pipelines judge an update by held-out validation. The training table is divided as $D=D_{\text{tr}}\sqcup D_{\text{val}}$ with $|D_{\text{val}}|=\rho N$. Parameters are updated on $D_{\text{tr}}$ only, that is, by minimizing $\hat J(\phi;D_{\text{tr}},\mathcal{Q}_{D_{\text{tr}}})$, which produces a family of candidates $\phi^{(0)}=\phi_0,\phi^{(1)},\dots,\phi^{(T)}$ (different step counts, or the steps of different learning rates). Each candidate is judged by the held-out risk
\begin{equation}
\hat R_{\text{val}}(\phi)=\frac{1}{|D_{\text{val}}|}\sum_{i\in D_{\text{val}}}\ell\big(p_\phi(\cdot\mid x_i,D_{\text{tr}}),\,y_i\big),
\label{eq:holdout-risk}
\end{equation}
which is \eqref{eq:episodic} under the single split $(D_{\text{tr}},D_{\text{val}})$; the pipeline returns the parameters at $\hat t=\arg\min_t\hat R_{\text{val}}(\phi^{(t)})$. Each $\phi^{(t)}$ is a function of $D_{\text{tr}}$ alone, and the rows of $D_{\text{val}}$ are independent of $D_{\text{tr}}$, hence for every fixed $t$
\[
\mathbb{E}\big[\hat R_{\text{val}}(\phi^{(t)})\mid D_{\text{tr}}\big]=R_{D_{\text{tr}}}(\phi^{(t)}),
\]
with conditional standard deviation $s_t/\sqrt{|D_{\text{val}}|}$, where $s_t$ is the standard deviation of the single-row loss given $D_{\text{tr}}$. At deployment the context is $D_{\text{tr}}$, or $D$ once the validation rows are put back.

\section{The Dilemma of Judging Adaptation in In-Context Learning}\label{sec:dilemma}

Section~\ref{sec:prelim} reduced existing fine-tuning pipelines to two stages: producing updates with the episodic objective (Section~\ref{sec:episodic}) and judging them by held-out validation (Section~\ref{sec:holdout}). This section analyses the statistical properties of both stages under in-context learning. We first characterize what the gradient of the episodic objective optimizes in expectation, showing that the benefit of adaptation varies across tasks and that the judging stage is therefore indispensable (Section~\ref{sec:bias-variance}). We then examine the two costs, in context and in stability, that held-out validation entails in in-context learning (Section~\ref{sec:holdout-cost}). Finally, we analyse why abandoning the held-out set and letting the training table judge its own updates is equally untenable: each row is at once a query and a context, its label noise acts in opposite directions under the two roles, and the in-table signal is systematically distorted (Section~\ref{sec:self-assessment}). The limitations of the two routes are distilled into three requirements (R1--R3) that a trustworthy judge must meet simultaneously.

\subsection{A Bias--Variance Characterization of the Task Gradient}\label{sec:bias-variance}

To see what the gradient of the episodic objective corrects, consider an analytically tractable setting, referred to below as the \textbf{linear-readout setting}: the features are treated as fixed; labels satisfy $y_i=f(x_i)+\varepsilon_i$ with $\varepsilon_i$ independent, zero-mean and of variance $\sigma^2$; for any partition $(C,Q)$ the query prediction is linear in the context labels, $\hat y_Q=A_{Q,C}(\phi)\,y_C$, where $A_{Q,C}(\phi)$ may depend on the features and on $\phi$ but not on the labels; the loss is $\ell(\hat y,y)=\tfrac12(\hat y-y)^2$; and the partition distribution $\mathcal{Q}_S$ does not depend on the labels. Let $b_{Q,C}(\phi)=f_Q-A_{Q,C}(\phi)f_C$ denote the bias vector of the partition.

\begin{lemma}[Bias--variance decomposition of the episodic objective]\label{lem:bias-variance}
In the linear-readout setting, for any partition distribution $\mathcal{Q}_S$,
\[
\mathbb{E}_\varepsilon\big[\hat J(\phi;S,\mathcal{Q}_S)\big]=\mathbb{E}_{(C,Q)\sim\mathcal{Q}_S}\Big[\frac{1}{2|Q|}\Big(\lVert b_{Q,C}(\phi)\rVert^2+\sigma^2\lVert A_{Q,C}(\phi)\rVert_F^2\Big)\Big]+\frac{\sigma^2}{2}.
\]
In particular, for the $K$-fold split ($|S|=N$), stack the blocks $A_{P_k,S\setminus P_k}$ into an $N\times N$ matrix $A(\phi)$, whose diagonal and within-fold blocks $P_k\times P_k$ are zero, and let $b=(I-A)f$. Then for any parameter direction $u$,
\[
\mathbb{E}_\varepsilon\big[\partial_u\hat J_K\big]=\partial_u\Big[\frac{1}{2N}\lVert b\rVert^2+\frac{\sigma^2}{2N}\lVert A\rVert_F^2\Big].
\]
\end{lemma}

The proof uses only $C\cap Q=\emptyset$: the noise of the query rows is independent of that of the context rows, so $\mathbb{E}\lVert y_Q-A_{Q,C}y_C\rVert^2=\lVert b_{Q,C}\rVert^2+\sigma^2|Q|+\sigma^2\lVert A_{Q,C}\rVert_F^2$ (Appendix~\ref{app:proof-bias-var}).

Lemma~\ref{lem:bias-variance} holds for every partition scheme in Section~\ref{sec:episodic}. Whatever way existing pipelines draw contexts and queries, their gradients therefore point in expectation to the same mechanism: re-balancing the bias and the variance of the in-context predictor, which can be viewed as a smoother acting on the context labels. The smoothing strength of the frozen backbone is set by the pretraining prior and corresponds to a noise level typical of that prior. When the irreducible noise $\sigma^2$ of the target task given the features is small, the variance term carries less weight, the smoother minimizing the decomposition moves towards finer interpolation, and its distance from the frozen smoother grows; conversely, when $\sigma^2$ is large, the variance term dominates and the correctable bias is limited. This yields a directly testable \textbf{empirical corollary}: \textbf{the larger gains of task-time adaptation should concentrate on low-noise tasks whose target is nearly determined by the features} (tested by label-noise injection in Section~\ref{sec:q2}). Because the benefit varies across tasks, a parameter update cannot be adopted unconditionally: the adaptation procedure must be able to judge whether an update actually lowers the deployment risk $R_D$. The next two subsections examine this judging stage.

\subsection{Conventional Held-Out Validation Incurs Context and Stability Costs}\label{sec:holdout-cost}

Existing pipelines carry out this judgement with the held-out validation of Section~\ref{sec:holdout}. Its unbiasedness comes from isolation: the rows of $D_{\text{val}}$ enter neither the loss of the update nor the context used for the update, so $\hat R_{\text{val}}$ is unbiased for $R_{D_{\text{tr}}}$. In in-context learning, however, this isolation comes with two costs.

\textbf{Context-reduction cost.} $\hat R_{\text{val}}$ estimates $R_{D_{\text{tr}}}(\phi)$, whereas the deployment target is $R_D(\phi)$: the $\rho N$ held-out rows serve as context neither in the update nor in its judgement. If deployment also reads only $D_{\text{tr}}$, the model loses this part of the context permanently. Experiments show that the loss is not negligible: on the held-out datasets of Section~\ref{sec:q1}, an equally configured ``LoRA + learning-rate search + validation-based early stopping'' averages $-1.9\%$ on binary classification relative to the frozen model; merely returning the 20\% held-out validation rows to the context at deployment lifts the same model to $+2.3\%$.

\textbf{Single-fold variance and deployment-mismatch cost.} Even if the validation rows are returned at deployment, the stopping step and the decision to adopt the update are still made from $\rho N$ rows. By Section~\ref{sec:holdout}, their standard deviation scales as $1/\sqrt{\rho N}$, a factor $1/\sqrt{\rho}$ larger than when all $N$ rows are used (about $2.2$ for $\rho=0.2$). Moreover, the model that is tested reads $D_{\text{tr}}$ as context, whereas the model that is deployed reads $D$. In the ablation of Appendix~\ref{sec:q3}, judging updates on a single fold reduces the mean improvement on all three task types.

\subsection{The Self-Defeating Dilemma of Training-Table Self-Assessment}\label{sec:self-assessment}

Both costs stem from holding rows out. A natural idea is therefore to abandon the held-out set and, following validation-free early stopping \citep{mahsereci2017,forouzesh2021,jamshidi2025gradstop}, to judge updates directly from the gradient signal of the complete training table: the $K$-fold episodic objective $\hat J_K(\phi;D)$ queries every row exactly once, and no query lies in its own context, so it appears that the training table could judge its own updates as cross-validation does. Concretely, let $h=\mathbb{E}[\nabla_\phi\hat J_K]$ be the transferable signal; two ready-made in-table signals are available. The first is the gradient energy $\lVert\nabla_\phi\hat J_K\rVert^2$ (the gradient-signal term in evidence-based validation-free criteria, \citealp{mahsereci2017}), i.e.\ the first-order decrease of the objective under a small step along the negative gradient. The second is the cross-fold agreement $\bar g_k\cdot\bar g_{k'}$ for $k\neq k'$ (corresponding to the inter-batch gradient-disparity criterion, \citealp{forouzesh2021}), i.e.\ the rows of one fold judging the update direction produced by another fold. In ordinary supervised learning, per-row gradients are mutually independent; the former is biased upwards by a variance term, while the latter is exactly unbiased, $\mathbb{E}[\bar g_k\cdot\bar g_{k'}]=\lVert h\rVert^2$. This is precisely why conventional validation-free criteria and cross-validation can be trusted.

In in-context learning this independence fails, because the rows of fold $k'$ are context for the queries of fold $k$, and vice versa. We keep the linear-readout setting, take $S=D$, and assume Gaussian noise. For a parameter direction $u$, let $\dot A_u=\partial_uA$, $\psi_u=\dot A_uf$, $M_u=(I-A)^\top\dot A_u$ and $h_u=\mathbb{E}[\partial_u\hat J_K]$; let $\bar g_{k,u}$ be the mean directional derivative over the query rows of fold $k$, $N_k=|P_k|$, and $\Pi_k$ the diagonal matrix that keeps the coordinates of fold $k$ and sets the rest to zero.

\begin{proposition}[Query--context interference]\label{prop:interference}
In the setting above:
\begin{enumerate}[label=(\roman*),leftmargin=2em,nosep]
\item $\displaystyle\mathbb{E}\big[(\partial_u\hat J_K)^2\big]=h_u^2+\frac{\sigma^2}{N^2}\lVert c_u\rVert^2+\frac{2\sigma^4}{N^2}\lVert\sym(M_u)\rVert_F^2$, where $c_u=(I-A^\top)\psi_u+\dot A_u^\top b$;
\item $\displaystyle\sum_{k\neq k'}N_kN_{k'}\Cov\big(\bar g_{k,u},\bar g_{k',u}\big)=\sigma^2\Big[-2\,\psi_u^\top A\,\psi_u+2\,b^\top\dot A_u\psi_u+\sum_{k\neq k'}d_u^{(k)}\cdot d_u^{(k')}\Big]+O(\sigma^4)$, where $d_u^{(k)}=-A^\top\Pi_k\psi_u+\dot A_u^\top\Pi_kb$.
\end{enumerate}
\end{proposition}

The exact expression of the $O(\sigma^4)$ term and the proof are given in Appendix~\ref{app:proof-interference}.

Proposition~\ref{prop:interference} originates in two pathways of the same label noise. Since $\partial_u\hat J_K=-\frac1N\sum_ir_i(\dot A_uy)_i$, with $r=(I-A)y$ the residual, dropping the common factor $-1/N$ shows that the noise $\varepsilon_j$ of row $j$ enters the gradient as a query through its own residual $r_j$, with coefficient $\psi_{u,j}$, and as context through the predictions for the queries of other folds, with coefficient $-\sum_iA_{ij}\psi_{u,i}+\sum_i\dot A_{u,ij}b_i$. The conventional view, which treats the context as fixed, sees only the former. When the smoothing weights are nonnegative and $\psi_u$ has the same sign on rows that serve as context for one another, $\psi_{u,j}$ and $-\sum_iA_{ij}\psi_{u,i}$ have opposite signs: the same noise acts on the gradient in \textbf{opposite directions} under the two roles.

It is this opposing action that distorts the two in-table signals in opposite directions. On the one hand, by (i), the expected gradient energy equals $\lVert h\rVert^2$ plus a nonnegative noise term, and therefore \textbf{overestimates} the transferable signal. On the other hand, by (ii), cross-fold agreement is no longer unbiased: its deviation from the independent case is exactly the cross-fold covariance, whose leading term $-2\sigma^2\psi_u^\top A\psi_u$ is the product of the query coefficient and the context coefficient of the same row's noise, and is negative under the sign condition above. For example, with equal-sized folds, $A$ the out-of-fold mean smoother, $\psi_u$ a constant vector and $b=0$, the $\sigma^2$ term of (ii) equals exactly $-\frac{K}{K-1}\sigma^2\lVert\psi_u\rVert^2$, and cross-fold agreement is systematically \textbf{underestimated} (Appendix~\ref{app:proof-interference}). In general the sign of the bias depends on $A$ and $\psi_u$, but unbiasedness no longer holds. Training-table self-assessment is thus \textbf{self-defeating}: the statistic that counts noise as signal is biased upwards, the statistic that tries to remove noise through cross-fold independence is biased downwards, and neither equals $\lVert h\rVert^2$.

Measurements on real backbones agree with this analysis. Taking the test gradient as ground truth and measuring the relative bias of the in-table signals across 63 regression units and 27 multiclass units, gradient energy clearly overestimates ($+0.59$ and $+0.83$), re-splitting the same rows into new folds before judging still leaves a positive bias ($+0.20$ and $+0.22$), and cross-fold agreement turns into underestimation ($-0.29$ and $-0.12$). Moreover, these biases depend on the unknown $f$ and the implicit $A$, which makes them hard to estimate within the table and subtract; the parametric bootstrap correction we attempted likewise failed to recover a usable signal (Appendix~\ref{app:variants}). The phenomenon indicates that as long as the rows used for judging took part in constructing the update, whether as queries or as context, the noise coupling introduced by the two roles enters the judgement.

\textbf{Design requirements.} Sections~\ref{sec:holdout-cost} and~\ref{sec:self-assessment} reveal a structural dilemma: held-out validation isolates the update from its judgement but sacrifices context and stability; training-table self-assessment keeps every row but is distorted by the loss of isolation. A trustworthy judging mechanism must therefore satisfy three requirements simultaneously:
\begin{itemize}
\item \textbf{R1 (isolation of update and judgement):} the rows that judge a parameter update must neither take part in the query loss of that update nor enter the context used by it.
\item \textbf{R2 (no loss of context):} obtaining unbiased judging evidence must not come at the price of fewer context rows available at inference.
\item \textbf{R3 (full-table coverage and deployment alignment):} the judging evidence should cover every row of the training table, and an adapted state certified under a subset context should transfer robustly to full-context deployment $R_D(\phi)$.
\end{itemize}

The widely used held-out validation (e.g.\ \citealp{thomas2024retrieval,feuer2024tunetables,rubachev2025finetuning}; the official TabICL fine-tuning pipeline) satisfies R1 but violates R2 and R3; abandoning the held-out set in favour of validation-free self-assessment based on in-table gradients or inter-batch disparities \citep{mahsereci2017,forouzesh2021,jamshidi2025gradstop} satisfies R2 but, in in-context learning, violates R1 because of query--context interference. The next section examines a minimal construction that meets all three requirements.

\section{DrTab: A Diagnosable Mechanism for Task-Time Adaptation}\label{sec:drtab}

Section~\ref{sec:dilemma} showed that a single held-out split isolates the update from its judgement, but the judgement covers only part of the rows, and the subset context it uses differs from full-table deployment; letting the training table judge itself, in turn, runs into query--context interference. DrTab keeps the backbone frozen, isolates the update and the judgement of each fold through a rotating held-out fold (R1), and lets every row contribute blinded evidence (the coverage part of R3).

\begin{figure}[htbp]
\centering
\includegraphics[width=\linewidth]{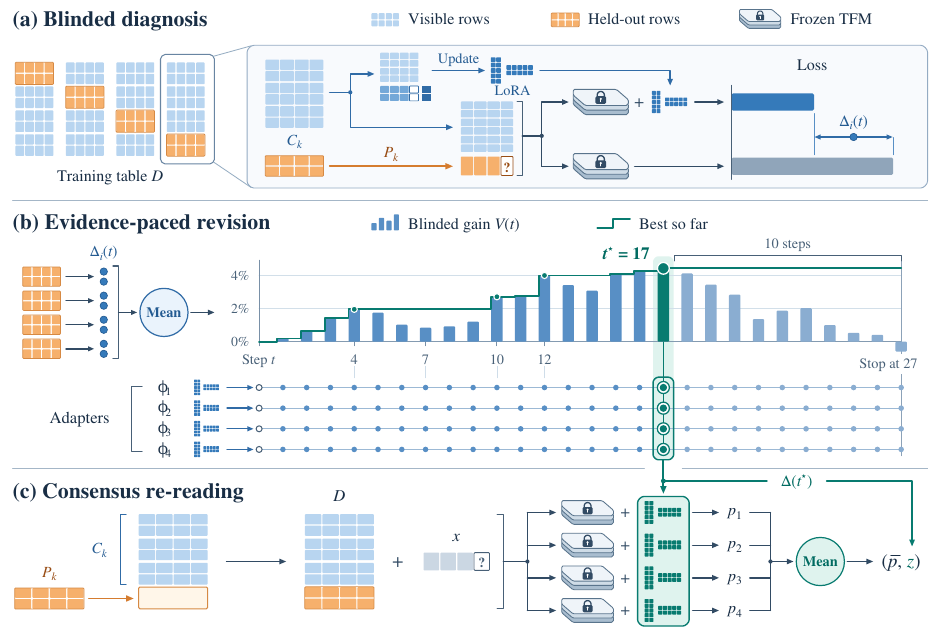}
\caption{Overview of DrTab and its correspondence with the three design requirements. (a) Blinded diagnosis: rotating held-out folds strictly isolate the visible update subset $C_k$ from the held-out judging rows $P_k$, cutting off query--context interference and measuring unbiased per-row loss reduction $\Delta_i(t)$ against the frozen TFM under the same context (R1). (b) Evidence-paced revision: per-row gains across all folds are averaged into the full-table blinded trajectory $V(t)$ (R3; shown in percentage form as the relative reduction $V_{\mathrm{rel}}(t)=V(t)/\mean_i L_i(\phi_0)$ for scale-free display), stopping early once patience is exhausted and rolling all adapters $\phi_1,\ldots,\phi_4$ back to the peak step $t^\star$ (or reverting to the frozen backbone when evidence is insufficient). (c) Consensus re-reading: returning the held-out rows restores the complete training table $D$ (R2); all retained adapters read $D$ for test query $x$, average their predictions into $\bar{p}$, and report the calibrated evidence score $z$ from $\Delta(t^\star)$, closing the context gap between subset testing and full-table deployment (R3).}
\label{fig:method}
\end{figure}

\hyperlink{alg:drtab}{Algorithm~1} gives the adaptation and prediction procedure of DrTab on a new task. Section~\ref{sec:blinded} defines the blind loss on held-out rows and uses it to assess the potential before an update and the improvement after it. Section~\ref{sec:revision} uses the full-table blinded trajectory to decide when to stop early, which step to retain, and whether to adopt the adaptation or revert. When the adaptation is adopted, Section~\ref{sec:reread} lets the adapters of all folds read the complete training table and averages their predictions (R2). Section~\ref{sec:theory} gives the theoretical guarantees for step selection and full-table deployment together with their conditions, and Appendix~\ref{sec:instantiation} lists the instantiation configuration used in the experiments. Figure~\ref{fig:method} summarizes how these components relate to the three design requirements.

\begin{tcolorbox}[colback=white,colframe=black!25,boxrule=0.5pt,
  arc=2pt,breakable=false,title={Algorithm 1\quad DrTab (diagnosable task-time adaptation)},
  colbacktitle=black!5,coltitle=black,fonttitle=\bfseries]
\small
\hypertarget{alg:drtab}{}
\textbf{Input:} training table $D$, test rows $X$, backbone $p_\phi$ ($\phi_0$ is the frozen model), number of folds $K$ (default 4), step budget $T_{\max}$, early-stopping patience, optional threshold $\tau$.
\begin{enumerate}[leftmargin=2em,label=\arabic*.,nosep]
\item Partition $D$ symmetrically into isolated judging folds $P_1,\ldots,P_K$; $C_k\leftarrow D\setminus P_k$; $\phi_k\leftarrow\phi_0$.
\item (Optional) Zero-step blinded diagnosis: compute $d_k$ on $C_k$ and blind-evaluate on $P_k$ to obtain $S_{\mathrm{hon}}$ and $z_0$.
\item For $t=1,\ldots,T_{\max}$, repeat steps 4--6.
\item For $k=1,\ldots,K$: update LoRA adapter $\phi_k$ within $C_k$ via \eqref{eq:episodic}.\hfill\mbox{\textit{[Evidence-paced revision]}}
\item For $k=1,\ldots,K$: blind-evaluate $\phi_k$ on $P_k$ with context $C_k$ to obtain $\Delta_i(t)$.\hfill\mbox{\textit{[Blinded diagnosis]}}
\item $V(t)\leftarrow\mean_i\Delta_i(t)$; break if $V$ has not reached a new maximum for the patience number of steps.
\item $t^\star\leftarrow\argmax_t V(t)$; compute the evidence score $z$ from $\Delta(t^\star)$.
\item If $V(t^\star)\le0$, or (the conservative rule is enabled and $z<\tau$): return $p_{\phi_0}(\cdot\mid X,D)$ and $z$.
\item Return $\frac{1}{K}\sum_kp_{\phi_k(t^\star)}(\cdot\mid X,D)$ and $z$.\hfill\mbox{\textit{[Consensus re-reading]}}
\end{enumerate}
\end{tcolorbox}

\twolinesubsection{Blinded Diagnosis: Unbiased Risk Estimation}{and a Calibrated Evidence Score}\label{sec:blinded}

Section~\ref{sec:self-assessment} showed that once the judging rows take part in constructing an update, whether as queries or as context, the self-assessment signal of the training table may be distorted. A fixed held-out split can isolate the two roles, but it shrinks the context used for validation and is limited by the variance of a single-fold judgement; if deployment keeps the same subset, prediction likewise forgoes the held-out rows (Section~\ref{sec:holdout-cost}). We use a rotating held-out fold to isolate every update from its judgement (R1), so that every row of the table can contribute blinded evidence and can also take part in the adaptation of the other folds. The judgement then covers the whole table, which corresponds to the coverage part of R3.

\textbf{Per-row blind loss.} Partition the $N$ rows of the training table $D$ into $K$ disjoint judging folds $P_1,\ldots,P_K$ whose union is $D$. For fold $k$, denote the visible subset by $C_k=D\setminus P_k$. Starting from the frozen parameters $\phi_k(0)=\phi_0$, an adaptation trajectory $\{\phi_k(t)\}_{t\geq0}$ is generated using $C_k$ only. The rows of the judging fold $P_k$ neither enter the supervised loss of this trajectory nor the context used to generate its updates. For $i\in P_k$, we define uniformly
\[
L_i(\phi)=\ell\big(p_\phi(\cdot\mid x_i,C_k),y_i\big),
\]
the loss of predicting the held-out row $i$ with $C_k$ as context, where the predictive map $p_\phi$ and the loss $\ell$ are those of Section~\ref{sec:deploy-risk}. Both diagnostics below are built on this single definition: before fine-tuning they measure its rate of decrease along a candidate direction, and after fine-tuning they measure its actual decrease relative to the frozen state.

\textbf{First-order potential diagnosis before fine-tuning.} Compute the gradient of objective~\eqref{eq:episodic} at $\phi_0$; under random splits, the episodic gradient estimate of Section~\ref{sec:episodic} is used. Negating and normalizing a nonzero gradient gives the candidate update direction
\[
g_k=\nabla_\phi\hat J(\phi_0;C_k,\mathcal{Q}_{C_k}),
\qquad d_k=-\frac{g_k}{\lVert g_k\rVert},
\]
where $\mathcal{Q}_{C_k}$ is the instance of the distribution $\mathcal{Q}_S$ of Section~\ref{sec:episodic} at $S=C_k$, which determines which rows of $C_k$ serve as context and which as queries; the concrete partition rule is given in Appendix~\ref{sec:instantiation}. Normalization fixes the length of the candidate direction, so that the blinded assessment concerns the direction itself. For any row $i\in P_k$ that did not take part in constructing $d_k$, a first-order expansion gives
\[
L_i(\phi_0)-L_i(\phi_0+\eta d_k)=\eta s_i+o(\eta),
\qquad s_i=-\nabla_\phi L_i(\phi_0)^\top d_k,
\qquad \eta\to0^+.
\]
If $s_i>0$, a small step along $d_k$ is expected to lower the loss of that row; the parameters remain at $\phi_0$ while $s_i$ is computed. Rotating the judging fold, every row contributes one $s_i$, which yields the zero-step blinded signal and the zero-step evidence score
\[
S_{\mathrm{hon}}=\frac{1}{N}\sum_{i=1}^{N}s_i,
\qquad z_0=\frac{S_{\mathrm{hon}}}{\sd(s)/\sqrt{N}},
\]
where $\sd(s)$ is the sample standard deviation of the per-row $s_i$. $S_{\mathrm{hon}}$ measures the average rate of local loss decrease, and $z_0$ measures the strength of this trend relative to sampling fluctuation. When both are clearly positive, the candidate direction carries a transferable signal of local improvement; when both are close to zero, the positive evidence of the current diagnosis is weak and the expected local gain is limited. \hyperlink{alg:drtab}{Algorithm~1} lists this step as an optional pre-update diagnosis; it also supplies the observable input for the local improvement bound of Section~\ref{sec:theory}.

\Needspace{4\baselineskip}
\textbf{Finite-step diagnosis of risk improvement during fine-tuning.} The first-order diagnosis describes the trend in the neighbourhood of the initial parameters. To measure the actual effect of multi-step updates and to identify the onset of overfitting, we compare, at step $t$, the loss of the same held-out row under the frozen and the adapted parameters:
\[
\Delta_i(t)=L_i(\phi_0)-L_i(\phi_k(t)),\qquad i\in P_k.
\]
A positive value means that the loss of the row has decreased, and a negative value means degradation. Every row of the table is blind-evaluated once per step and the results are averaged, which gives the full-table blinded trajectory
\[
V(t)=\frac{1}{N}\sum_{i=1}^{N}\Delta_i(t),
\qquad
V_{\mathrm{rel}}(t)=\frac{V(t)}{\frac{1}{N}\sum_{i=1}^{N}L_i(\phi_0)}.
\]
For scale-free visualization across tasks, Figure~\ref{fig:method}(b) displays the normalized relative blinded gain $V_{\mathrm{rel}}(t)$ as a percentage; since the baseline loss denominator $\frac{1}{N}\sum_{i=1}^{N}L_i(\phi_0)>0$ does not depend on $t$, both the peak step $t^\star=\argmax_t V(t)=\argmax_t V_{\mathrm{rel}}(t)$ and the standardized evidence score $z$ below are strictly invariant to this normalization. The peak step $t^\star$ selected in Section~\ref{sec:revision} corresponds to the largest average blinded decrease among the evaluated candidate steps. On small-sample or high-noise tasks, random fluctuation can push the peak mean slightly above zero even when the true improvement is zero. To measure this mean against the per-row fluctuation, we define the evidence score of the peak step
\[
z=\frac{V(t^\star)}{\sd(\Delta(t^\star))/\sqrt{N}},
\]
where $\sd(\Delta(t^\star))$ is the sample standard deviation of the per-row improvements at the peak step. This $t$-like score removes the units of the loss and, through $\sqrt{N}$, folds the sample size into the standardization, so that the strength of evidence can be compared on a common scale across tasks and loss metrics. Section~\ref{sec:revision} uses $V(t)$ to select the step and, on tasks with weak signal or high risk, uses a calibrated evidence threshold to decide between adopting that step and reverting to the frozen model.

\begin{proposition}[Unbiasedness of blinded diagnosis]\label{prop:unbiased}
In the i.i.d.\ setting of Section~\ref{sec:deploy-risk}, suppose that the partition into judging folds is independent of the observations and that, once the data-independent optimization randomness is fixed, the direction $d_k$ and the trajectory states $\phi_k(t)$ are measurable functions of $C_k$ alone. Then, given $C_k$, for any $i\in P_k$ and any fixed step $t$,
\[
\begin{aligned}
\mathbb{E}[s_i\mid C_k]
  &=-\nabla_\phi R_{C_k}(\phi_0)^\top d_k,\\
\mathbb{E}[\Delta_i(t)\mid C_k]
  &=R_{C_k}(\phi_0)-R_{C_k}(\phi_k(t)),
\end{aligned}
\]
where $R_{C_k}$ is the out-of-sample conditional risk of Section~\ref{sec:deploy-risk} with context $C_k$. Moreover, given $C_k$, the variables $\{\Delta_i(t):i\in P_k\}$ within the same judging fold are conditionally i.i.d.
\end{proposition}

Because the visible subsets $C_k$ overlap across folds, we use $z_0$ and the peak score $z$ as standardized, cross-task comparable evidence scores, and calibrate the conservative decision threshold via a correlation-preserving multiplier bootstrap in Section~\ref{sec:revision} (with the corresponding false-adoption guarantee in Section~\ref{sec:theory}).

The per-fold unbiasedness follows from the sample independence between the judging fold and the visible subset (proof in Appendix~\ref{app:proof-unbiased}). The first-order identity further requires that the gradient of the risk can be interchanged with the expectation. Under these conditions, the two conditional-expectation identities also hold for nonlinear in-context learning backbones and differentiable losses; the linear readout with squared loss of Section~\ref{sec:bias-variance} is one such setting.

\Needspace{4\baselineskip}
\textbf{Empirical check.} Taking the test gradient as reference on real backbones and comparing the relative estimation bias of the candidate signals in the order regression / multiclass, the bias is $+0.59/+0.83$ for gradient energy, $-0.29/-0.12$ for cross-fold agreement, and $+0.03/-0.01$ for blinded diagnosis. Once the judging rows are isolated, the measured bias moves close to zero, in agreement with the query--context interference analysis of Section~\ref{sec:self-assessment}.

\twolinesubsection{Evidence-Paced Revision: Dynamic Control}{from the Full-Table Blinded Trajectory}\label{sec:revision}

As stated in Section~\ref{sec:bias-variance}, the room for adaptation varies across tasks. A fixed small number of updates may miss the gain on low-noise tasks, while persistent updating on high-noise tasks may lead to overfitting. Within a given step budget, we use the full-table blinded trajectory $V(t)$ defined in Section~\ref{sec:blinded} to decide when to end the iteration, which step to retain, and whether to adopt the adaptation at all. Each row takes its turn in the judgement and in the updates of the other folds, which avoids permanently withholding training rows for a fixed validation set and lets the blinded assessment cover the whole table (R3). Restoring the complete context at deployment (R2) is described in Section~\ref{sec:reread}.

\textbf{Updating and monitoring.} At step $t$, each fold updates its adapter according to \eqref{eq:episodic} using only its own visible subset $C_k$. The per-row improvements $\Delta_i(t)$ are then computed on the corresponding $P_k$ with $C_k$ as context and pooled into $V(t)$. For a $t$ fixed in advance, the parameter state of each fold is generated from $C_k$ alone, so the per-fold unbiasedness of Proposition~\ref{prop:unbiased} applies to the blinded assessment at that step. The pooled score across folds is used to control the iteration.

Whenever $V(t)$ reaches a new running maximum, the step is recorded and the patience counter is reset. The iteration ends when the number of consecutive steps without a new maximum reaches the preset patience, or when it reaches the budget $T_{\max}$. Denote the last evaluated step by $T_{\mathrm{eval}}$. The concrete settings of the step budget and the patience are given in Appendix~\ref{sec:instantiation}.

\textbf{Selecting the retained step.} Among the evaluated candidate steps, we select the one with the largest full-table average blinded improvement,
\[
t^\star\in\argmax_{1\leq t\leq T_{\mathrm{eval}}} V(t).
\]
All folds use the same $t^\star$ and roll their parameters back to $\phi_k(t^\star)$. The candidate step is chosen by the full-table average improvement, whereas the evidence score $z$ is computed from the per-row improvements at that step.

\textbf{Adopting or reverting.} The adoption conditions of the default rule and of the conservative rule are, respectively,
\[
\begin{aligned}
\text{default rule:} && V(t^\star)&>0,\\
\text{conservative rule:} && V(t^\star)&>0\quad\text{and}\quad z\geq\tau.
\end{aligned}
\]
When the active rule is satisfied, $\{\phi_k(t^\star)\}_{k=1}^{K}$ is passed to consensus re-reading in Section~\ref{sec:reread}. If the blinded trajectory shows no positive improvement anywhere, or if the evidence falls below the threshold when the conservative rule is enabled, the procedure reverts to the frozen model $\phi_0$. With a single update configuration and an isolated blinded signal, this procedure dispenses with task-specific step-size radii, learning-rate searches by task type, and gating based on in-table gradients.

\textbf{Calibrating the conservative threshold.} Even if the score at a fixed step can be approximately calibrated under the null hypothesis, the peak selected from many steps by $V(t)$ is susceptible to random fluctuation. Adopting an update on the sole basis of $V(t^\star)>0$ calls for particular attention to false adoption on small samples and on tasks with distribution shift. To calibrate the threshold $\tau>0$, we extend the standardization of Section~\ref{sec:blinded} to every candidate update step and write
\[
z(t)=\frac{V(t)}{\sd(\Delta(t))/\sqrt{N}},
\qquad z=z(t^\star).
\]
The per-row blinded sequences of adjacent steps are highly correlated, and a simple union bound, which ignores this correlation, may be conservative. We therefore use a Gaussian multiplier bootstrap that preserves the correlation structure across steps to estimate, under the no-improvement null, the 5\% critical value of the trajectory maximum $\max_t z(t)$, i.e.\ the 95th percentile of its null distribution. Over 1141 benchmark runs, the median of this critical value is 2.43, with 10th--90th percentiles of 2.28--2.61; accordingly, the conservative configuration uses $\tau=2.5$ throughout. This value is an empirical calibration from the benchmark runs; the additional condition used by the bound on the false-adoption probability is stated in Corollary~\ref{cor:false-adoption} of Section~\ref{sec:theory}.

\twolinesubsection{Consensus Re-reading: Closing the Context Gap}{between Subset Testing and Full-Table Deployment}\label{sec:reread}

\textbf{Taking the full table as context.} When Section~\ref{sec:revision} adopts the adaptation, each fold retains the state $\phi_k(t^\star)$ selected jointly by the full-table blinded assessment. The blinded assessment tests each fold's state with $C_k$ as context. At deployment, the $K$ low-rank adapters are each attached to the frozen backbone, and every adapter reads the complete training table $D$, thereby retaining the predictive context provided by the held-out rows (R2).

\textbf{Averaging the fold predictions.} For a test row $x$, the predictions of the adapters are averaged with equal weights:
\[
\bar p(\cdot\mid x,D)=\frac{1}{K}\sum_{k=1}^{K}p_{\phi_k(t^\star)}(\cdot\mid x,D).
\]
Probability distributions are averaged for classification and point predictions for regression, so the adapted states already generated and judged for each fold are used directly. Denote the deployment risk of the consensus prediction by
\[
R_D(\bar p)=\mathbb{E}_{(x,y)\sim\mathcal{P}}\big[\ell(\bar p(\cdot\mid x,D),y)\mid D\big].
\]

\begin{proposition}[Risk bound of the consensus under convex losses]\label{prop:consensus}
If the loss $\ell$ is convex in the predictive output, as are the log loss for classification and the squared or quantile loss for regression, then Jensen's inequality gives
\[
R_D(\bar p)\leq\frac{1}{K}\sum_{k=1}^{K}R_D\big(\phi_k(t^\star)\big).
\]
\end{proposition}

The right-hand side is the average risk of the members when each reads the full table. The blinded assessment is carried out under subset contexts, whereas the complete context provides different predictive conditions; how the risk improvements under the two contexts are related (R3) is governed by the context-stability condition of Section~\ref{sec:theory}.

\textbf{Comparison with a single adapter.} Aggregation over folds reduces sensitivity to any single data partition by combining complementary adapted predictors verified on disjoint judging folds. Appendix~\ref{sec:q3} compares consensus re-reading against retraining a single full-table adapter under the exact same blinded step selection, showing that multi-fold consensus both strengthens regression accuracy and cuts extreme tail risk roughly in half.

\subsection{Theoretical Guarantees}\label{sec:theory}

\textbf{Subset risk and observed score.} As before, $V(t)$ denotes the full-table blinded mean and $t^\star$ the step with the largest $V(t)$ among the update steps actually evaluated. Let $N_k=|P_k|$ and $\omega_k=N_k/N$. The corresponding fold-weighted out-of-sample risk improvement is
\[
G(t)=\sum_{k=1}^{K}\omega_k\big[R_{C_k}(\phi_0)-R_{C_k}(\phi_k(t))\big].
\]
For any $t$ fixed in advance, the per-fold conditional expectations of Proposition~\ref{prop:unbiased} give $\mathbb{E}[V(t)-G(t)]=0$. Set $V(0)=G(0)=0$ for the frozen state. The available update candidates are limited by $T_{\max}$, and the evaluation actually reaches $T_{\mathrm{eval}}\leq T_{\max}$. To analyse the candidates before early stopping, we consider for each fold the trajectory generated from $C_k$ alone and extended to $T_{\max}$ under the same update rule. The full-table blinded score controls when observation stops and which step is retained, while the update rule of each fold still follows Section~\ref{sec:revision}.

\textbf{Context-stability condition.} Let $\xi_K\geq0$ bound the amount by which the risk improvement of a candidate state can decay when the context is switched from $C_k$ to the full table $D$. The following inequality is required to hold for every candidate state $\phi_k$ of every fold under analysis:
\[
R_D(\phi_0)-R_D(\phi_k)
\geq R_{C_k}(\phi_0)-R_{C_k}(\phi_k)-\xi_K.
\]
When the judging folds carry equal weight and the loss is convex in the prediction, Proposition~\ref{prop:consensus} transfers the lower bounds on the members' full-table risk improvement to the consensus prediction.

\begin{theorem}[Full-context improvement bound from blinded evidence]\label{thm:improvement}
Suppose the loss is convex in the prediction, the judging folds carry equal weight, and the context-stability condition holds. Let $0<\delta<1$.

\textbf{(i) Local improvement before updating.} Suppose $R_{C_k}$ is locally $L$-smooth near the frozen point and the per-row first-order blinded signals satisfy $|s_i|\leq B_0$. Define
\[
\varepsilon_0=B_0\sqrt{\frac{2K\log(2K/\delta)}{N}},
\qquad \eta=\frac{(S_{\mathrm{hon}}-\varepsilon_0)_+}{L},
\qquad (a)_+=\max(a,0).
\]
If the segment from $\phi_0$ to $\phi_0+\eta d_k$ along each $d_k$ lies within the smooth neighbourhood, then the consensus re-reading $\bar p^{(1)}$ of these one-step states satisfies, with probability at least $1-\delta$,
\[
R_D(\phi_0)-R_D(\bar p^{(1)})
\geq\frac{(S_{\mathrm{hon}}-\varepsilon_0)_+^2}{2L}-\xi_K.
\]

\textbf{(ii) Deployment improvement of multi-step adaptation.} If $|\Delta_i(t)|\leq B$ for the prespecified candidate steps, let
\[
\varepsilon=B\sqrt{\frac{2K\log(2KT_{\max}/\delta)}{N}}.
\]
Then, with probability at least $1-\delta$, the following lower bound holds for the consensus prediction at the selected candidate step, which in the adoption branch is the actual output of the algorithm:
\[
R_D(\phi_0)-R_D(\bar p^{(t^\star)})\geq V(t^\star)-\varepsilon-\xi_K.
\]
\end{theorem}

Part (i) analyses a one-step construction whose step size is set by the first-order evidence; it shows how a local improvement signal translates into a risk bound. The multi-step Adam updates used in the experiments are described in Appendix~\ref{sec:instantiation}. In part (ii), the right-hand side subtracts the estimation error $\varepsilon$ and the context-switching cost $\xi_K$ from the observed blinded improvement; the reversion branch uses the same frozen model and corresponds to zero improvement.

\begin{theorem}[Near-optimality of step selection]\label{thm:near-optimal}
Under the bounded per-row blinded condition above, with probability at least $1-\delta$,
\[
G(t^\star)\geq\max_{1\leq t\leq T_{\mathrm{eval}}}G(t)-2\varepsilon.
\]
\end{theorem}

The comparison here concerns the true improvement of the evaluated candidate steps under subset contexts. If the default rule reverts, the actual choice can be recorded as $t=0$, and the same near-optimality bound applies to the candidate set that includes the frozen state. The conservative rule additionally uses an evidence threshold; the theorem then constrains the candidate update step selected before the threshold test.

\textbf{Origin of the probability bounds.} For each fold and each prespecified candidate step, we apply Proposition~\ref{prop:unbiased} and a bounded concentration inequality conditionally on the $C_k$ of that fold, remove the conditioning, and take a union bound over the $KT_{\max}$ fold--step combinations. Aggregating the per-fold errors with weights $\omega_k$ and using $\sum_k\sqrt{N_k}\leq\sqrt{KN}$ yields $|V(t)-G(t)|\leq\varepsilon$ simultaneously over all candidate steps. Theorem~\ref{thm:improvement}(ii) then applies the context-stability condition and Proposition~\ref{prop:consensus} on this event. Theorem~\ref{thm:near-optimal} compares the empirical and true values at the selected step and at the truly optimal step, which produces two terms of $\varepsilon$. Theorem~\ref{thm:improvement}(i) follows from the same per-fold concentration applied to directional derivatives, together with local smoothness and Proposition~\ref{prop:consensus}. Detailed proofs are given in Appendix~\ref{app:proof-theorems}.

The step-selection concentration bound scales as $O(\sqrt{K\log(KT_{\max}/\delta)/N})$ in the full table size $N$, ensuring that full-table blinded assessment converges steadily to the optimal stopping step as sample size grows.

\begin{corollary}[Conditional false-adoption bound of the conservative rule]\label{cor:false-adoption}
Under the null hypothesis that no candidate step yields a true improvement, if the score of every prespecified candidate step satisfies $\Pr\{z(t)\geq\tau\}\leq1-\Phi(\tau)+o(1)$, where $\Phi$ is the standard normal distribution function, then for fixed $T_{\max}$ the false-adoption probability of the conservative rule is at most $T_{\max}(1-\Phi(\tau))+o(1)$.
\end{corollary}

The corollary follows directly from a union bound over candidate steps; Section~\ref{sec:revision} further leverages step-to-step correlation via the multiplier bootstrap on the trajectory maximum to obtain a tight, practical conservative threshold.

\textbf{Empirical verification of context stability.} Direct measurements on the design set confirm that subset-certified improvements transfer robustly to full-context deployment: for instance, on \texttt{airfoil\_self\_noise}, the subset blinded improvement is $7.6\%$ while full-context deployment achieves $12.6\%$--$13.9\%$ test error reduction, demonstrating that blinded gains carry over cleanly during consensus re-reading.

\section{Experimental Analysis}\label{sec:experiments}

Our experiments are organized around four research questions that systematically test the theoretical analysis of Section~\ref{sec:dilemma} and the diagnostic mechanism of Section~\ref{sec:drtab}. (Q1) Once the judging dilemma is resolved, how does task-time adaptation actually perform relative to the frozen backbone and to existing held-out validation baselines (Section~\ref{sec:q1})? (Q2) Which tasks genuinely offer room for adaptation, and can the evidence score distinguish them in advance (Section~\ref{sec:q2})? (Q3) What do full-table blinded coverage, consensus re-reading and the conservative threshold each contribute (consolidated across all five backbones and all 94 datasets by task type in Appendix~\ref{sec:q3})? (Q4) Do the observed regularities hold across backbones, and how does the method behave on scientific data with distribution shift (Section~\ref{sec:q4})?

\subsection{Experimental Protocol}\label{sec:protocol}

\textbf{Datasets and splits.} We evaluate on 94 public tabular benchmarks spanning TabArena-v0.1 (51 datasets; \citealp{erickson2026tabarena}) and a combined pool from the AutoML Benchmark \citep{gijsbers2024amlb} and OpenML-CTR23 \citep{fischer2023openml} (43 datasets), totaling 35 binary classification, 11 multiclass classification, and 48 regression tasks. Following the official outer splits (the first three splits for datasets with up to 30K training rows and the first split otherwise) yields 250 dataset--split units in total. End-to-end comparisons (Table~\ref{tab:main_performance_task}) and five-backbone ablations (Appendix~\ref{sec:q3}) cover all 94 datasets; fine-grained comparisons against official full-parameter fine-tuning and component diagnostics (Tables~\ref{tab:main} and~\ref{tab:tabswift}) are reported on a 59-dataset subset (23 binary, 4 multiclass, 32 regression).

\textbf{DrTab instantiation.} All tasks and backbones share a single DrTab configuration (outer blinded folds $K=4$, rank-8 LoRA adapters on in-context attention layers, Adam optimization with early stopping, and full-table consensus re-reading); the complete configuration table and implementation details are given in Appendix~\ref{sec:instantiation}.

\textbf{Baselines.} To disentangle the effect of the judging mechanism from that of the adapter architecture, besides the frozen TabICLv2 and \textbf{official fine-tuning + re-reading} (the full-parameter fine-tuning pipeline of the TabICL library with default settings, reading the complete training table at prediction time), we construct two held-out validation baselines with fully matched configurations. \textbf{LoRA-ES} uses the same low-rank adapter, optimizer, loss and step budget as DrTab, holds out 20\% of the training rows for validation, performs learning-rate search over $\{10^{-4},3\times10^{-4},10^{-3},3\times10^{-3},10^{-2}\}$ with early stopping, and predicts with the remaining 80\% as context. \textbf{LoRA-ES + re-reading} is identical to the former except that the 20\% held-out validation rows are returned to the context at inference. Official fine-tuning runs out of memory on 5 wide or large tables even with exclusive use of 80\,GB of GPU memory, so comparisons involving it are made on the remaining 54 datasets completed by all methods.

\textbf{Evaluation metrics.} We report AUC for binary classification, log loss for multiclass classification, and RMSE for regression. To aggregate across datasets on a common scale, we measure relative error reduction over the frozen backbone (with error defined as $1-\text{AUC}$, log loss, and RMSE, respectively), averaging first across splits within each dataset and then across datasets.

\twolinesubsection{Overall Performance of Task-Time Adaptation}{and the Cost of Holding Out (Q1)}\label{sec:q1}

\begin{table*}[t]
    \centering
    \definecolor{drgreen}{RGB}{24,143,75}
    \newcommand{\elorank}[2]{\ensuremath{\mathbf{#1}_{\mkern4mu{\color{drgreen}\uparrow\,#2}}}}
    \newcommand{\boldvalue}[1]{\ensuremath{\mathbf{#1}}}
    \newcommand{\drrowstrut}{\rule[-0.7ex]{0pt}{3.2ex}}
    \newcommand{\drname}[1]{\drrowstrut Dr.\,#1}
    \small
    \setlength{\tabcolsep}{3.5pt}
    \renewcommand{\arraystretch}{1.12}
    \begin{tabularx}{\linewidth}{@{}l*{4}{>{\hsize=1.06\hsize\centering\arraybackslash}X}*{3}{>{\hsize=0.92\hsize\centering\arraybackslash}X}@{}}
        \toprule
        & \multicolumn{4}{c}{\textbf{(a) TabArena-v0.1}} & \multicolumn{3}{c}{\shortstack{\textbf{(b) AutoML Subset}\\[-1pt]\textbf{+ OpenML-CTR23}}} \\
        \cmidrule(lr){2-5}\cmidrule(lr){6-8}
        \textbf{Model}
        & \shortstack{\textbf{Overall}\\[-1pt]{\scriptsize Elo $\uparrow$}}
        & \shortstack{\textbf{Binary}\\[-1pt]{\scriptsize Elo $\uparrow$}}
        & \shortstack{\textbf{Multi.}\\[-1pt]{\scriptsize Elo $\uparrow$}}
        & \shortstack{\textbf{Reg.}\\[-1pt]{\scriptsize Elo $\uparrow$}}
        & \shortstack{\textbf{Binary}\\[-1pt]{\scriptsize AUC (\%) $\uparrow$}}
        & \shortstack{\textbf{Multi.}\\[-1pt]{\scriptsize LogLoss $\downarrow$}}
        & \shortstack{\textbf{Reg.}\\[-1pt]{\scriptsize RMSE $\downarrow$}} \\
        \midrule
        LightGBM & \underline{1387.2} & \underline{1394.3} & \underline{1440.0} & 1428.5 & 86.271 & \underline{0.3258} & 8313.2 \\
        XGBoost & 1337.9 & 1347.8 & 1384.9 & 1366.4 & 86.472 & 0.3349 & 8175.9 \\
        CatBoost & 1377.6 & 1377.6 & 1432.4 & \underline{1436.6} & \underline{87.285} & 0.3848 & \underline{7803.5} \\
        Random Forest & 1166.9 & 1151.8 & 1319.0 & 1152.2 & 86.843 & 0.4464 & 9473.0 \\
        MLP (NN-Torch) & 1257.6 & 1290.7 & 1299.0 & 1206.9 & 80.796 & 0.4107 & 8724.1 \\
        AutoGluon & \boldvalue{1454.3} & \boldvalue{1458.4} & \boldvalue{1501.6} & \boldvalue{1523.4} & \boldvalue{87.919} & \boldvalue{0.3138} & \boldvalue{7637.4} \\
        \midrule
        TabICLv2 & \underline{$1546.3$} & \underline{$1570.7$} & $1542.1$ & \underline{$1614.5$} & $89.559$ & \underline{$0.2013$} & $7272.9$ \\
        \rowcolor{drblue}
        \drname{TabICLv2} & \elorank{1598.8}{2} & \elorank{1607.9}{1} & \elorank{1604.5}{5} & \elorank{1711.0}{7} & \boldvalue{89.620} & \boldvalue{0.1776} & \underline{\boldvalue{6984.1}} \\
        \addlinespace[2pt]
        LimiX-2M & $1198.6$ & $1169.5$ & $1405.0$ & $1193.4$ & $88.848$ & $0.3885$ & $7886.2$ \\
        \rowcolor{drblue}
        \drname{LimiX-2M} & \elorank{1202.0}{2} & \elorank{1170.7}{1} & \elorank{1407.3}{1} & \elorank{1203.9}{3} & \boldvalue{88.852} & \boldvalue{0.3554} & \boldvalue{7574.9} \\
        \addlinespace[2pt]
        TabPFN-v2 & $1187.5$ & $1181.9$ & $1457.9$ & $1070.3$ & $88.343$ & \boldvalue{0.3644} & $8168.7$ \\
        \rowcolor{drblue}
        \drname{TabPFN-v2} & \elorank{1190.2}{1} & \elorank{1182.0}{1} & \elorank{1458.2}{1} & \elorank{1083.4}{2} & \boldvalue{88.350} & \boldvalue{0.3644} & \boldvalue{7884.3} \\
        \addlinespace[2pt]
        TabSwift & $1120.5$ & $1123.9$ & $1222.0$ & $1080.6$ & $86.230$ & $0.2747$ & $7202.0$ \\
        \rowcolor{drblue}
        \drname{TabSwift} & \elorank{1128.7}{1} & \elorank{1129.1}{1} & \elorank{1227.2}{2} & \elorank{1101.2}{3} & \boldvalue{86.571} & \boldvalue{0.2279} & \boldvalue{6965.6} \\
        \addlinespace[2pt]
        TabFM & $1461.1$ & $1472.1$ & \underline{$1650.7$} & $1423.4$ & \underline{$89.863$} & $0.2341$ & $7100.0$ \\
        \rowcolor{drblue}
        \drname{TabFM} & \elorank{1462.6}{1} & \elorank{1473.0}{1} & \elorank{1651.7}{1} & \elorank{1427.1}{1} & \boldvalue{89.876} & \boldvalue{0.2292} & \boldvalue{7087.4} \\
        \bottomrule
    \end{tabularx}
    \caption{\textbf{End-to-end prediction performance across five TFM backbones on all 94 datasets.} Dr.\ denotes the DrTab mechanism of Section~\ref{sec:drtab} applied to each backbone. All TabArena-v0.1 Elo ratings are computed in the same unified 94-method pool across the 51 TabArena-v0.1 datasets, and AutoML Subset + OpenML-CTR23 reports matched-split means across the remaining 43 datasets. Green subscripts report rank gains over the corresponding frozen backbone on TabArena-v0.1, and boldface marks the better value within each backbone pair (or classical block).}
    \label{tab:main_performance_task}
\end{table*}

\begin{figure}[!htbp]
\centering
\includegraphics[width=\linewidth]{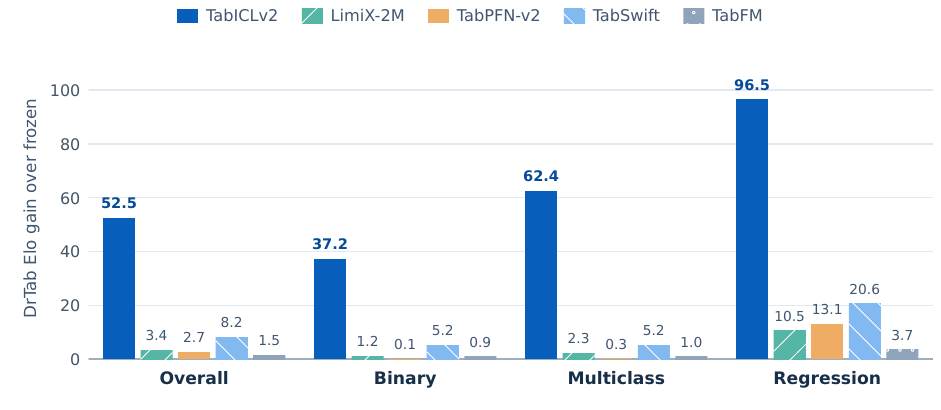}
\caption{TabArena-v0.1 Elo gains over the corresponding frozen backbone. Each group uses the same scale. DrTab on TabICLv2 leads the overall, binary and regression boards in Table~\ref{tab:main_performance_task}. DrTab on TabFM leads the multiclass board.}
\label{fig:bench_general}
\end{figure}

\textbf{DrTab improves Elo and rank on every TabArena board across all five backbones.} Table~\ref{tab:main_performance_task} compares TabICLv2~\citep{qu2026tabiclv2}, LimiX-2M~\citep{zhang2025limix,wang2026limix2m}, TabPFN-v2~\citep{hollmann2025accurate}, TabSwift~\citep{liu2026tabswift}, and TabFM~\citep{kong2026tabfm} with AutoGluon and classical learners. The largest Elo gains for TabICLv2 arise in regression and multiclass classification (Figure~\ref{fig:bench_general}). After adaptation, TabICLv2 leads the overall, binary and regression boards, while TabFM leads the multiclass board. On AutoML Subset and OpenML-CTR23, all five backbones improve binary AUC and regression RMSE while matching or lowering multiclass log loss.

\begin{table}[!htbp]
\centering
\normalsize
\begin{resultgrid}[1.13]{lrrrrrr}
\toprule
 & \multicolumn{2}{c}{\bfseries Binary} & \multicolumn{2}{c}{\bfseries Multiclass} & \multicolumn{2}{c}{\bfseries Regression} \\
\cmidrule(lr){2-3}\cmidrule(lr){4-5}\cmidrule(lr){6-7}
\textbf{Method} & \textbf{Impr.} & \textbf{Rank} & \textbf{Impr.} & \textbf{Rank} & \textbf{Impr.} & \textbf{Rank} \\
\midrule
Frozen TabICLv2 & --- & 3.42 & --- & 3.33 & --- & 4.08 \\
LoRA-ES & $-1.65\%$ & 4.25 & $-0.85\%$ & 5.00 & $+5.92\%$ & 3.74 \\
LoRA-ES + re-reading & \underline{$+2.09\%$} & \underline{2.50} & \underline{$+3.88\%$} & \underline{2.33} & $+7.42\%$ & 2.65 \\
Official FT + re-reading & $+1.17\%$ & 2.85 & $+3.32\%$ & 3.00 & \underline{$+7.79\%$} & \underline{2.52} \\
\DrTabRow
\textbf{DrTab} & $\mathbf{+2.37\%}$ & \textbf{1.98} & $\mathbf{+4.58\%}$ & \textbf{1.33} & $\mathbf{+8.36\%}$ & \textbf{2.02} \\
\bottomrule
\end{resultgrid}
\caption{Error improvement relative to the frozen TabICLv2 and average rank on the held-out set. Statistics are over the 54 datasets completed by all five methods (20 binary, 3 multiclass, 31 regression); ``Rank'' is the average rank by dataset-level error (lower is better).}
\label{tab:main}
\end{table}

\begin{figure}[!htbp]
\centering
\includegraphics[width=\linewidth]{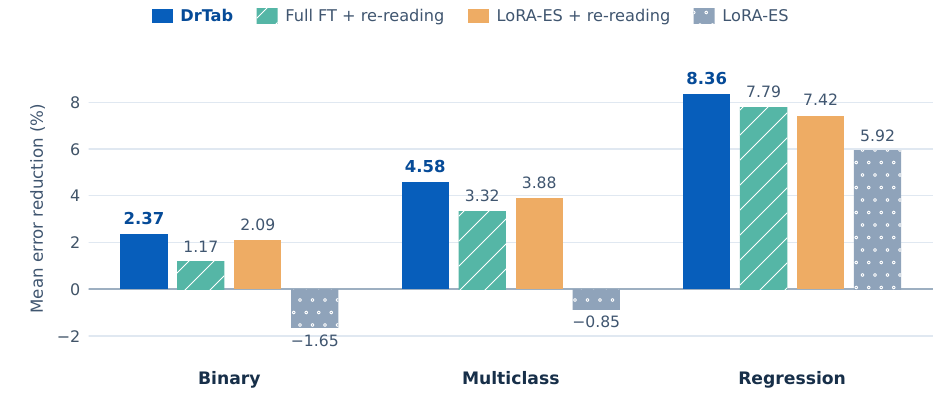}
\caption{TabICLv2 on the 54 datasets shared by all methods. DrTab achieves the largest mean error reduction in each task type. The zero line represents the frozen model.}
\label{fig:matched_icl}
\end{figure}

\textbf{Step-by-step breakdown: why DrTab outperforms every matched baseline across all task types.} Table~\ref{tab:main} and Figure~\ref{fig:matched_icl} compare all five methods on the 54 shared datasets in a progressive design contrast that isolates where DrTab's advantage comes from. First, comparing LoRA-ES with LoRA-ES + re-reading---which share the exact same low-rank adapters, five-point learning-rate search, and early-stopping rule---merely returning the held-out 20\% validation rows to the inference context turns average gains from negative to positive on both binary and multiclass classification while further reducing regression error, directly confirming the hold-out cost of Section~\ref{sec:holdout-cost} (requirement R2). Second, even with full-context re-reading, full-parameter fine-tuning (Official FT + re-reading) trails low-rank adaptation on classification due to higher update variance and runs out of memory on 5 wide or large tables, whereas DrTab stably covers every benchmark with $<1\%$ rank-8 attention parameters. Third, holding both the low-rank parameterization and full-context inference fixed, DrTab still delivers the largest mean error reduction and best mean rank across all three task types ahead of LoRA-ES + re-reading---demonstrating that performance depends not only on restoring context at inference, but crucially on replacing noisy single-split early stopping with leak-free full-table blinded assessment and single-adapter deployment with multi-fold consensus re-reading.

\textbf{Comparison with specialized TFM adaptation methods (LoCalPFN and TuneTables).} To benchmark directly against retrieval-based fine-tuning (LoCalPFN; \citealp{thomas2024retrieval}) and prompt tuning (TuneTables; \citealp{feuer2024tunetables}) on their native pretrained TabPFN architecture, we evaluate all four methods across all 38 compatible classification benchmarks (578 official splits: 33 TabArena-v0.1 datasets with 528 splits and 5 AutoML/OpenML datasets with 50 splits; Table~\ref{tab:localpfn-tunetables}). While TuneTables and LoCalPFN each deliver clear gains in overall and per-type TabArena Elo over the frozen backbone, holding out validation rows still caps their binary AUC and leaves a substantial margin to DrTab across every metric: DrTab leads LoCalPFN by $+37.8$ overall Elo ($+43.6$ over TuneTables), cuts multiclass log loss further, and achieves the top mean rank ($1.37$) and largest average relative error reduction ($+4.17\%$) across all 38 benchmarks.

\begin{table}[!htbp]
\centering
\small
\begin{resultgrid}[1.16]{lrrrrrrr}
\toprule
 & \multicolumn{5}{c}{\textbf{TabArena-v0.1 (33 datasets, 528 splits)}} & \multicolumn{2}{c}{\textbf{All 38 Datasets}} \\
\cmidrule(lr){2-6}\cmidrule(lr){7-8}
\textbf{Method} & \resulthead{Overall}{Elo $\uparrow$} & \resulthead{Binary}{Elo $\uparrow$} & \resulthead{Multi.}{Elo $\uparrow$} & \resulthead{Binary}{AUC (\%) $\uparrow$} & \resulthead{Multi.}{LogLoss $\downarrow$} & \textbf{Impr.\ $\uparrow$} & \textbf{Rank $\downarrow$} \\
\midrule
TabPFN (Frozen) & 940.5 & 976.6 & 813.8 & \underline{81.809} & 0.3724 & --- & 3.18 \\
TuneTables & 951.8 & 980.5 & \underline{872.7} & 81.778 & \underline{0.3642} & \underline{$+1.63\%$} & 2.82 \\
LoCalPFN & \underline{957.6} & \underline{989.7} & 858.3 & 81.753 & 0.3648 & $+1.55\%$ & \underline{2.63} \\
\DrTabRow
\textbf{DrTab} & \textbf{995.4} & \textbf{1025.3} & \textbf{913.1} & \textbf{82.144} & \textbf{0.3519} & $\mathbf{+4.17\%}$ & \textbf{1.37} \\
\bottomrule
\end{resultgrid}
\caption{Direct comparison against TuneTables \citep{feuer2024tunetables} and LoCalPFN \citep{thomas2024retrieval} on their native TabPFN classification checkpoint across all 38 compatible benchmarks (578 official splits: 528 TabArena-v0.1 units and 50 AutoML/OpenML units). TuneTables and LoCalPFN use their standard held-out validation protocol (10\% holdout); ``Impr.'' and ``Rank'' report the macro-average relative error reduction over Frozen ($\uparrow$) and mean rank across all 38 datasets ($\downarrow$). Boldface marks the best value in each column.}
\label{tab:localpfn-tunetables}
\end{table}

\FloatBarrier
\twolinesubsection{When Adaptation Helps and the Diagnostic Power}{of the Evidence Score (Q2)}\label{sec:q2}

\textbf{Gains concentrate on low-noise tasks whose features closely determine the target.} Across the 59 diagnostic datasets, the largest reductions occur in formal verification time, hardware frame rate, wave energy simulation, and video transcoding time. These targets are nearly deterministic functions of their inputs, consistent with the bias--variance analysis in Section~\ref{sec:bias-variance}. By contrast, on high-noise tasks such as \texttt{socmob}, the blinded evidence score stays low and the conservative setting automatically reverts to preserve frozen performance.

\textbf{Blinded evidence predicts the ordering of adaptation gains.} Across 145 splits, the Spearman correlations between evidence and test gain are 0.65 for TabICLv2 and 0.71 for TabSwift. Median gains are close to zero at low scores and rise with stronger evidence. On 70 diagnostic splits, the initial blinded score has a rank correlation of 0.60 with final gain, compared with $-0.12$ for training-table gradient energy. Evaluating the update direction on independent rows provides a more useful signal than gradient magnitude alone.

\begin{figure}[htbp]
\centering
\includegraphics[width=\linewidth]{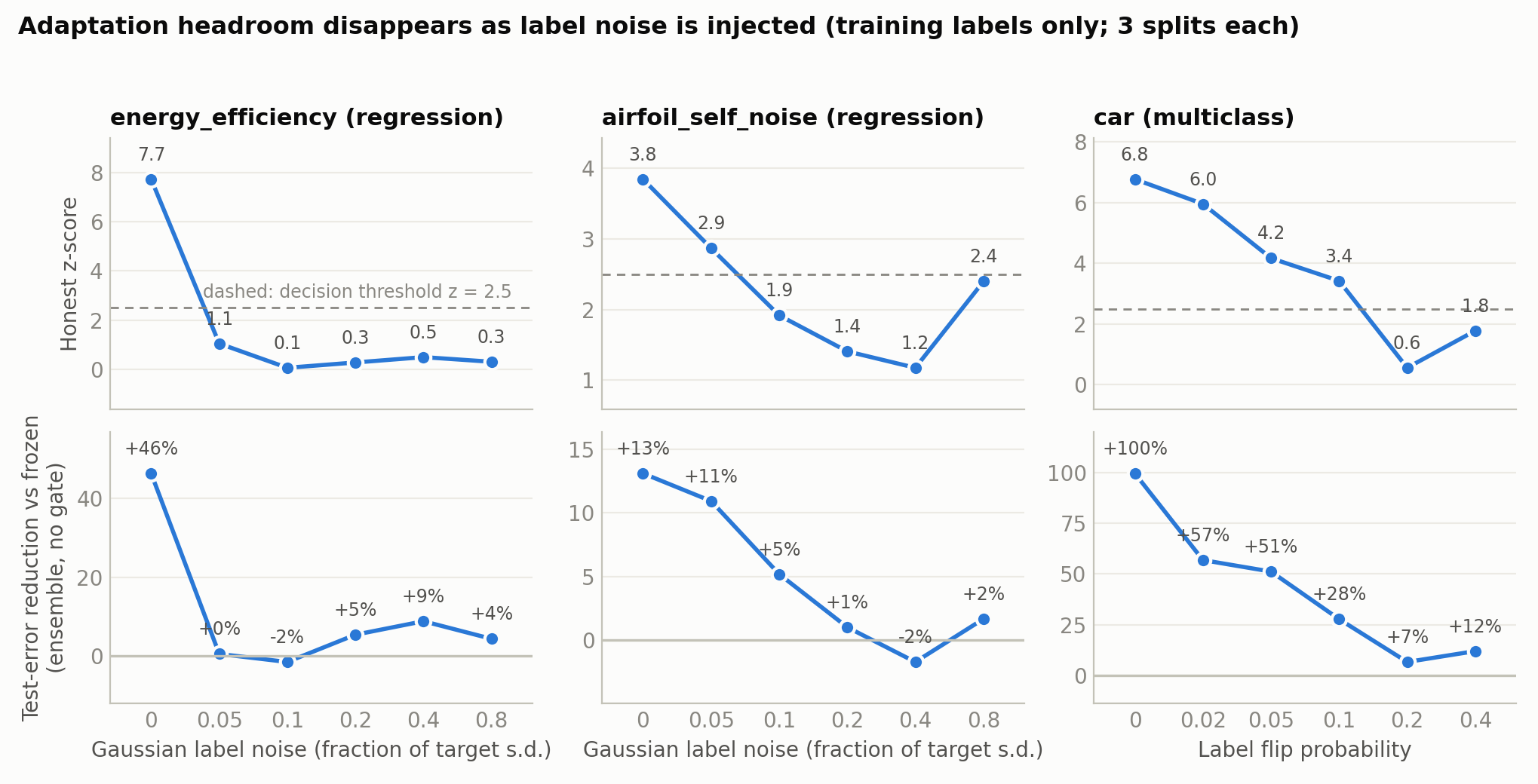}
\caption{As training-label noise rises from zero to moderate levels, blinded evidence and test gains fall together. At high noise levels, the evidence score stays below $z=2.5$ on all three tasks.}
\label{fig:noise}
\end{figure}

\textbf{Label-noise injection directly verifies the low-noise mechanism and threshold robustness.} To test the empirical corollary of Section~\ref{sec:bias-variance} directly, we inject controlled noise into the training labels only, keeping the test labels clean (Figure~\ref{fig:noise}). Across all three tasks, as noise increases from clean to moderate levels, the blinded evidence score and the actual test-error reduction drop sharply together: on \texttt{energy\_efficiency}, the evidence score is $7.7$ and test error falls by $46.4\%$ without noise, collapsing immediately to $z=1.1$ and $+0.5\%$ under Gaussian noise of just $5\%$ of the target standard deviation; \texttt{airfoil\_self\_noise} (noise $0\to 0.4$) and the multiclass task \texttt{car} (random label-flip rate $0\to 0.2$) exhibit the same sharp co-moving decay. Crucially, even when severe noise introduces mild finite-sample fluctuations at the extreme right end of the curves, the blinded evidence score stays strictly below the conservative decision threshold ($z<2.5$) across every high-noise point on all three tasks, ensuring reliable reversion rather than spurious adaptation in noise-dominated regimes. This joint collapse---and reliable sub-threshold abstention under severe noise---confirms that blinded diagnosis accurately tracks the correctable bias room as irreducible noise $\sigma^2$ grows.

\textbf{Summary of component ablations (Q3; full five-backbone and 94-dataset tables in Appendix~\ref{sec:q3}).} To isolate what each design element contributes, Appendix~\ref{sec:q3} dissects DrTab across all 94 datasets and all five backbones (Tables~\ref{tab:multibk_abl}--\ref{tab:ablation} and Figure~\ref{fig:bench_backbones}), establishing four clear, additive effects: (i) \textbf{full-context re-reading (R2)} eliminates the hold-out cost---removing re-reading (reverting to LoRA-ES) sharply degrades overall gains on every backbone and turns aggregate performance negative on TabPFN-v2 and TabFM; (ii) \textbf{full-table blinded coverage (R1 and R3)} is the primary driver behind DrTab's margin over re-reading baselines---restricting $K=4$ blinded assessment to a single fold lowers accuracy and mean rank across all five backbones, hurts every task type, and substantially widens worst-case regression tail risk; (iii) \textbf{multi-fold consensus re-reading (R2 and Proposition~\ref{prop:consensus})} reduces prediction variance and stabilizes tail behavior---replacing consensus averaging with a single full-table adapter consistently reduces pairwise win rate, top-1 share, and mean gains across all five backbones; and (iv) \textbf{conservative evidence gating (Corollary~\ref{cor:false-adoption})} preserves nearly all aggregate gain while providing a clean risk-control knob for high-risk or distribution-shifted deployments, whereas removing learning-rate warm-up and view rotation leaves five-backbone performance virtually unchanged, confirming that DrTab's gains stem from blinded diagnosis and consensus re-reading rather than training-schedule heuristics.

\twolinesubsection{Cross-Backbone Consistency and Boundary Analysis}{on Scientific Data (Q4)}\label{sec:q4}

\begin{figure}[!htbp]
\centering
\includegraphics[width=\linewidth]{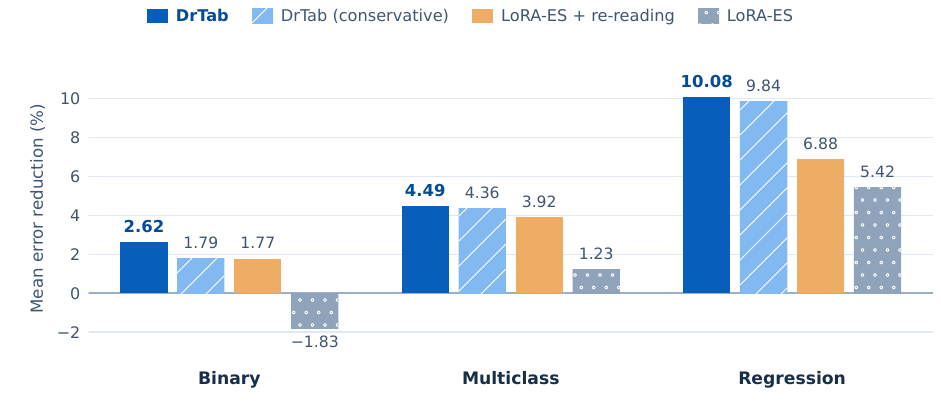}
\caption{DrTab leads all three task types on TabSwift. The conservative rule requires $z\geq 2.5$.}
\label{fig:matched_swift}
\end{figure}

\textbf{DrTab also delivers the largest average gain in each task type on TabSwift.} For TabSwift~\citep{liu2026tabswift}, we attach the adapters to all 24 in-context layers and use squared error for the point-prediction regression head (Appendix~\ref{sec:instantiation}). The margin over the two LoRA-ES baselines is largest on regression (Table~\ref{tab:tabswift}, Figure~\ref{fig:matched_swift}). Across the same 59 datasets, per-task gains on TabSwift and TabICLv2 have Spearman correlations of 0.65 for binary classification and 0.73 for regression. The two backbones largely agree on which tasks benefit most from adaptation.

\begin{table}[!htbp]
\centering
\normalsize
\begin{resultgrid}[1.13]{lrrr}
\toprule
\textbf{Method} & \textbf{Binary} & \textbf{Multiclass} & \textbf{Regression} \\
\midrule
LoRA-ES & $-1.83\%$ & $+1.23\%$ & $+5.42\%$ \\
LoRA-ES + re-reading & $+1.77\%$ & $+3.92\%$ & $+6.88\%$ \\
\DrTabRow
\textbf{DrTab} & $\mathbf{+2.62\%}$ & $\mathbf{+4.49\%}$ & $\mathbf{+10.08\%}$ \\
\DrTabRow
DrTab (conservative rule) & \underline{$+1.79\%$} & \underline{$+4.36\%$} & \underline{$+9.84\%$} \\
\bottomrule
\end{resultgrid}
\caption{Error reduction relative to frozen TabSwift on 59 held-out datasets without retuning.}
\label{tab:tabswift}
\end{table}

\textbf{Cross-backbone overall ranking and architecture-agnostic generalization across all 94 datasets.} Ranking all 21 evaluated methods (five Dr.\ models, five frozen backbones, five LoRA-ES baselines, and six classical/AutoML baselines) by dataset-level error across all 94 benchmarks, Dr.~TabICLv2 attains the best overall mean rank ($3.66$). Full five-backbone comparisons against matched fine-tuning baselines and core component ablations appear in Appendix~\ref{sec:q3} (Table~\ref{tab:multibk_abl} and Figure~\ref{fig:bench_backbones}); the consistent gain hierarchy observed across TabICLv2, LimiX-2M, TabPFN-v2, TabFM, and TabSwift confirms that the improvements from full-table blinded diagnosis and consensus re-reading do not depend on a particular pretraining prior or model architecture, transferring reliably as a backbone-agnostic adaptation mechanism.

\textbf{On small scientific datasets with distribution shift, the conservative rule selectively captures high-evidence gains while guarding against negative transfer.} We further examine DrTab's adaptive gating behaviour on Matbench~\citep{dunn2020benchmarking}, JARVIS~\citep{choudhary2024jarvis}, MoleculeNet~\citep{wu2018moleculenet} (Tox21, SIDER, ClinTox, QM8/QM9), and superconductivity data~\citep{hamidieh2018supercon} under each benchmark's native scaffold or composition split. Across all 52 tasks and endpoints, the conservative rule selectively activates adaptation on the 9 high-evidence endpoints ($z\ge 2.5$), led by first-principles quantum-chemistry targets (e.g.\ an endpoint of QM8 with $z=29$ and a 2.8\% MAE reduction; an endpoint of QM9 with $z=20.5$ and a 4.2\% reduction), in line with the expectation for low-noise physical simulations. On strongly scaffold-shifted bioassays such as SIDER where unconstrained fine-tuning risks degradation, the conservative rule automatically abstains on low-evidence endpoints and preserves frozen predictions, maintaining robust performance under distribution shift.

\subsection{Computational Cost}\label{sec:cost}

DrTab requires less adaptation time than the matched five-rate search in every table-size regime, with the largest speedup on large tables. Compared with official full-parameter fine-tuning---which runs out of memory on 5 wide or large tables even on an 80\,GB GPU---DrTab modifies less than $1\%$ of parameters via low-rank adapters, keeping peak memory close to frozen inference while completing every benchmark reliably. At deployment, consensus re-reading aggregates four adapter passes (roughly $4\times$ frozen inference latency; Appendix~\ref{app:runtime}); because all four adapters share the frozen upstream row and column encodings, caching those representations can further reduce inference overhead.

\section{Cross-Domain Evaluation Across Scientific Benchmarks}\label{sec:ai4sci}

General-purpose tabular foundation models offer strong out-of-the-box in-context inference, yet real scientific and industrial workflows rarely arrive as clean i.i.d.\ tables: they combine structured tabular descriptors with domain modalities (3D molecular conformers, protein sequences, periodic crystal structures, or sequential reaction logs), operate under severe sample scarcity, and routinely test extrapolation across unseen alloy grades, molecular scaffolds, mutational regimes, or experimental sources. Across these settings, DrTab serves as a unified adaptive bridge between pretrained general-purpose TFMs and concrete scientific tasks: domain encoders and physical descriptors project heterogeneous scientific objects into compact tabular evidence columns or summary tokens, while DrTab's blinded diagnosis, evidence-paced revision, and consensus re-reading calibrate whether and how far to adapt the shared TFM backbone to each task's residual structure without sacrificing precious training context. We evaluate this workflow across 39 primary tasks (plus supplementary re-checks) spanning six industrial and scientific domains: metallurgy and mechanical properties, chemical reaction condition and process optimization, drug discovery and molecular activity, molecular physicochemical and quantum-chemical properties, protein and viral capsid engineering, and inorganic crystalline materials.

\subsection{Scope and Evaluation Protocol}\label{sec:ai4sci-scope}

The 39 primary tasks comprise SteelBench~\citep{volkov2026steelbench} (12 tasks), Summit/Olympus closed-loop process optimization~\citep{felton2021summit,hase2021olympus} (6 tasks), MoleculeNet~\citep{wu2018moleculenet} classification (8 tasks) and regression (6 tasks), FLIP protein engineering~\citep{dallago2021flip} (2 tasks), and superconductivity~\citep{hamidieh2018supercon} plus Matbench/JARVIS inorganic crystal benchmarks~\citep{dunn2020benchmarking,choudhary2024jarvis} (5 tasks). Additional splits and new initializations on the same benchmarks are reported separately as supplementary re-checks and are not double-counted in the 39 primary tasks.

\paragraph{Evaluation protocol.} DrTab uses TabICLv2 as its backbone across all six domains. The label TabICLv2 denotes the frozen baseline with task-specific inputs. These include composition and processing variables for alloys, reaction conditions and component descriptors for process optimization, concatenated molecular features for MoleculeNet, amino acid frequencies and sequence length for FLIP, and composition or crystal descriptors for materials. DrTab applies the procedure in Section~\ref{sec:drtab} to domain representations and can combine TabICLv2 predictions with a GP surrogate in closed-loop optimization. Gains over TabICLv2 reflect the full pipeline, including changes in representation. The tables specify the splits, seed counts, and metrics for each benchmark. For direct domain-level comparison, external specialized baselines are drawn from the published literature and official leaderboards for Uni-Mol~\citep{zhou2023unimol}, FLIP~\citep{dallago2021flip,mollon2025exploring}, Matbench~\citep{dunn2020benchmarking}, and JARVIS-Leaderboard~\citep{choudhary2024jarvis}.

\begin{figure}[!htbp]
\centering
\includegraphics[width=\linewidth]{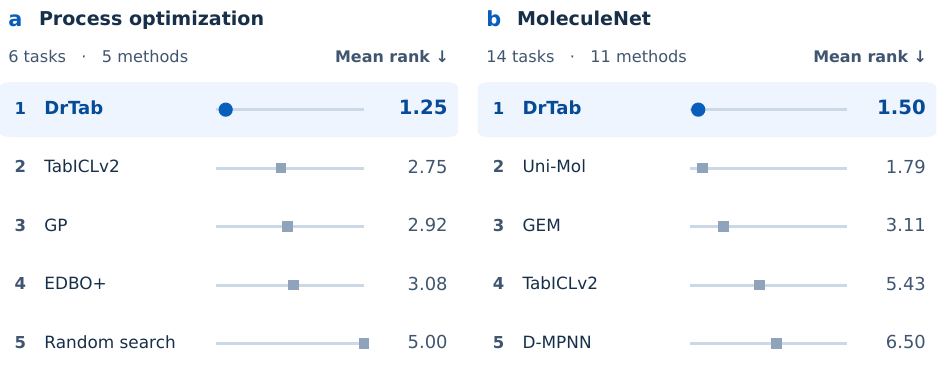}
\caption{Mean rank on six process optimization and fourteen MoleculeNet tasks. DrTab ranks first in both suites. Lower is better. Each panel shows the five highest-ranked methods with complete coverage. The line spans ranks 1 to 5 in (a) and 1 to 11 in (b).}
\label{fig:suite_ranks}
\end{figure}

Figure~\ref{fig:suite_ranks} compares methods on process optimization and MoleculeNet. Within each suite we include methods with complete coverage, rank them by the original metric on each task, assign average ranks to ties and weight tasks equally. DrTab achieves the best mean rank in both suites.

\FloatBarrier
\subsection{Metallurgy and Mechanical Properties (SteelBench)}\label{sec:ai4sci-steel}

\textbf{Domain challenge and how DrTab bridges it.} In alloy design and metallurgical quality control, mechanical properties such as yield strength (YS), elongation (EL), and ultimate tensile strength (UTS) are strongly shaped by nonlinear interactions between elemental composition and heat-treatment conditions (such as austenitizing and tempering temperatures), alongside additional factors---including workpiece geometry, thermomechanical processing history, and mechanical testing protocols---that are often incompletely recorded in experimental databases containing only hundreds to a few thousand alloys, together with missing process records, heterogeneous label definitions across mills (minimum specification guarantees versus measured values), and sharp distribution shifts when generalizing to unseen steel grades, alloy families, or data sources. Pure tree models overfit the high-leverage sparse splits and degrade sharply under cross-family or cross-source extrapolation, while a frozen TFM's generic smoothing prior cannot adjust to the steep composition--processing response surfaces of a specific alloy property or missingness pattern. DrTab bridges this gap by combining domain material representations and missingness indicators with its three core mechanisms: full-table blinded diagnosis (R1/R3) reliably separates tasks with genuine residual signal from heavily shifted cross-source splits where conservative reversion to the frozen backbone avoids negative transfer; evidence-paced revision adapts low-rank in-context attention to task-specific metallurgical interactions without requiring a separate validation holdout that would discard scarce training grades; and consensus re-reading (R2) restores every observed alloy into the inference context so out-of-distribution grades can draw on all nearest compositional analogues.

\begin{figure}[!htbp]
\centering
\includegraphics[width=\linewidth]{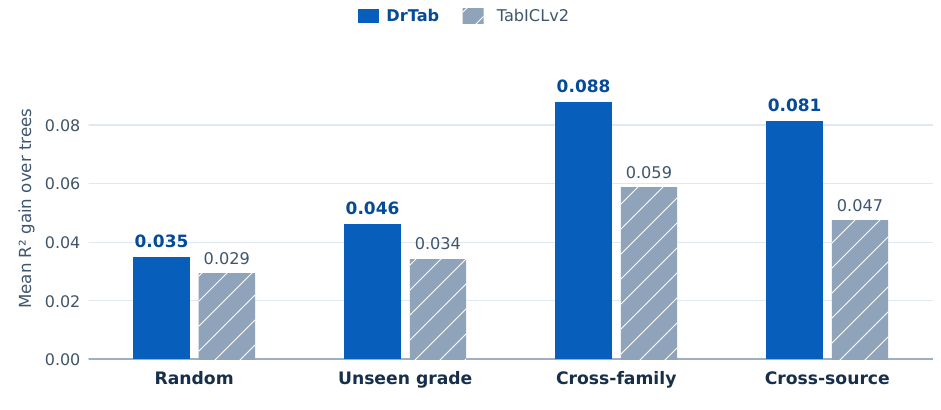}
\caption{SteelBench. Bars show the mean $R^2$ gain over a common tree baseline, giving equal weight to YS, EL and UTS within each split. The reference is random forest for unseen-grade UTS and CatBoost elsewhere.}
\label{fig:bench_steel}
\end{figure}

SteelBench~\citep{volkov2026steelbench} evaluates yield strength (YS), elongation (EL), and ultimate tensile strength (UTS) under unseen-grade (grouping by steel grade so held-out grades are predicted from their elemental composition and recorded heat-treatment temperatures rather than grade identifiers), random, cross-family, and cross-source generalization splits, measured by global $R^2$ ($\uparrow$) computed over concatenated out-of-fold predictions (Figure~\ref{fig:bench_steel}). For the four focal tasks (Table~\ref{tab:steel-main}), unseen-grade YS and EL cover 1{,}000 and 661 rows (5 folds each), while cross-family and cross-source UTS cover 1{,}360 rows (17 folds and 3 folds, respectively). The remaining eight tasks are reported in Table~\ref{tab:steel-rest}. DrTab improves mean $R^2$ over frozen TabICLv2 under each split. The margin widens under family and source shifts, with cross-source elongation moving from negative to positive $R^2$.

\begin{table}[!htbp]
\centering
\normalsize
\begin{resultgrid}[1.12]{lrrrr}
\toprule
 & \multicolumn{2}{c}{\textbf{Unseen grade}} & \multicolumn{1}{c}{\textbf{Cross-family}} & \multicolumn{1}{c}{\textbf{Cross-source}} \\
\cmidrule(lr){2-3}\cmidrule(lr){4-4}\cmidrule(lr){5-5}
\textbf{Method} & \textbf{YS} & \textbf{EL} & \textbf{UTS} & \textbf{UTS} \\
\midrule
TabICLv2 & \underline{0.3140} & \underline{0.6841} & \underline{0.4171} & \textbf{0.0866} \\
CatBoost & 0.2742 & 0.6599 & 0.3387 & \underline{0.0442} \\
Random Forest & 0.2656 & 0.6152 & 0.3024 & 0.0087 \\
Ridge & 0.1237 & 0.3690 & $-0.1993$ & $-12.3863$ \\
HistGB & 0.2736 & 0.5976 & 0.1483 & 0.0040 \\
\DrTabRow
\textbf{DrTab} & \textbf{0.3284} & \textbf{0.7021} & \textbf{0.4177} & \textbf{0.0866} \\
\bottomrule
\end{resultgrid}
\caption{Global $R^2$ ($\uparrow$) on the four focal SteelBench tasks. Best values per column are bolded (ties all bolded).}
\label{tab:steel-main}
\end{table}

\begin{table}[!htbp]
\centering
\small
\begin{resultgrid}[1.12]{lrrrrrrrr}
\toprule
 & \multicolumn{1}{c}{\textbf{Grade}} & \multicolumn{3}{c}{\textbf{Random}} & \multicolumn{2}{c}{\textbf{Cross-family}} & \multicolumn{2}{c}{\textbf{Cross-source}} \\
\cmidrule(lr){2-2}\cmidrule(lr){3-5}\cmidrule(lr){6-7}\cmidrule(lr){8-9}
\textbf{Method} & \textbf{UTS} & \textbf{UTS} & \textbf{YS} & \textbf{EL} & \textbf{YS} & \textbf{EL} & \textbf{YS} & \textbf{EL} \\
\midrule
TabICLv2 & \underline{0.4817} & \underline{0.7729} & \underline{0.4938} & \underline{0.6573} & \underline{0.0318} & 0.3412 & \underline{$-0.1748$} & \underline{$-0.0070$} \\
Best classical baseline & 0.4434 & 0.7399 & 0.4519 & 0.6448 & $-0.1000$ & \underline{0.3759} & $-0.2025$ & $-0.0788$ \\
\DrTabRow
\textbf{DrTab} & \textbf{0.4852} & \textbf{0.7798} & \textbf{0.4997} & \textbf{0.6621} & \textbf{0.0444} & \textbf{0.4161} & \textbf{$-$0.1271} & \textbf{0.0476} \\
\bottomrule
\end{resultgrid}
\caption{$R^2$ ($\uparrow$) on the remaining eight SteelBench tasks. The best classical baseline is Random Forest for grade-split UTS and CatBoost for the other seven columns.}
\label{tab:steel-rest}
\end{table}

\FloatBarrier
Supplementary unseen-grade split checks confirm the same pattern: DrTab outperforms the matched classical tree baseline on both new YS splits and remains closely competitive on the two new EL splits.

\FloatBarrier
\twolinesubsection{Chemical Reaction Condition and Process Optimization}{(Summit / Olympus)}\label{sec:ai4sci-bo}

\textbf{Domain challenge and how DrTab bridges it.} Closed-loop chemical reaction condition optimization seeks high-yield or multi-objective Pareto-optimal synthesis conditions (catalysts, ligands, bases, solvents, additives, temperatures, residence times, and catalyst loadings) within a tight budget of a few dozen sequential evaluations. Existing Bayesian optimization surrogates such as Gaussian Processes (GP) and EDBO+ rely on smooth stationary kernels over discrete or mixed-variable encodings, struggling when categorical reaction components (e.g., catalysts, ligands, bases, solvents, and additives) interact non-smoothly across sparse combinatorial grids; conversely, standard fine-tuning cannot afford to hold out 20\% of 32--80 observations for validation without crippling surrogate accuracy. DrTab resolves this tension directly: chemical descriptors and reaction-scale features translate categorical reaction components into structured columns for TabICLv2, while blinded out-of-fold diagnosis scores predictive ranking and uncertainty calibration on every observed reaction without sacrificing a single data point from the context (R1--R2), guiding adaptive calibration and TabICLv2--GP distribution fusion at each sequential iteration so the acquisition function consistently locates higher-yield and larger-hypervolume operating regions.

\begin{figure}[!htbp]
\centering
\includegraphics[width=\linewidth]{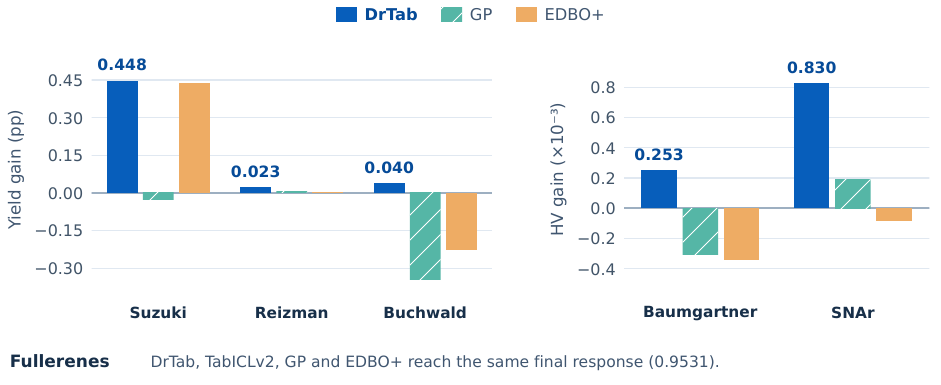}
\caption{Final performance relative to frozen TabICLv2 at a budget of 80 observations, averaged over ten starts. Left, yield gain in percentage points. Right, hypervolume gain in thousandths. The labels above the blue bars give the DrTab gains.}
\label{fig:bench_bo}
\end{figure}

We evaluate DrTab on six \emph{in silico} closed-loop reaction condition optimization benchmarks from Summit~\citep{felton2021summit} and Olympus~\citep{hase2021olympus}, which simulate sequential experimentation via kinetic models, pretrained data-driven emulators, or published experimental reaction datasets. Each method starts from the same 10 initializations (seeds 0--9, 32 initial observations each) and runs sequential feedback to a total budget of 80 observations (Table~\ref{tab:bo-main}, Figure~\ref{fig:bench_bo}). Three benchmarks optimize single-objective reaction yield (\% $\uparrow$): Suzuki (Olympus \texttt{suzuki\_edbo}, Suzuki--Miyaura coupling), Reizman (Summit \texttt{reizman\_suzuki\_case1}, Reizman Suzuki--Miyaura coupling Case~1), and Buchwald (Olympus \texttt{buchwald\_a}, Buchwald--Hartwig amination). Two Summit benchmarks are bi-objective and evaluated by the hypervolume (HV $\uparrow$) of the observed Pareto front under fixed normalization scales and a common reference point: Baumgartner (\texttt{baumgartner\_yield\_cost}, C--N cross-coupling) jointly maximizes yield and minimizes reagent cost, while SNAr (nucleophilic aromatic substitution in flow) jointly maximizes space-time yield (STY) and minimizes the environmental factor (E-factor). On Fullerenes (Olympus \texttt{fullerenes}), the objective is the combined mole fraction ($\uparrow$) of mono- and bis-adducts formed through successive Diels--Alder cycloadditions of \emph{o}-quinodimethane to $\mathrm{C}_{60}$. DrTab matches or exceeds frozen TabICLv2, GP, EDBO+~\citep{torres2022edboplus}, and random search on all six benchmarks.

\begin{table}[!htbp]
\centering
\normalsize
\begin{resultgrid}[1.14]{lrrrrrr}
\toprule
\textbf{Method} & \textbf{Suzuki} & \textbf{Baumgartner} & \textbf{SNAr} & \textbf{Reizman} & \textbf{Buchwald} & \textbf{Fullerenes} \\
\midrule
TabICLv2 & 98.498 & \underline{0.7513} & 0.8728 & 91.412 & \underline{55.526} & \textbf{0.9531} \\
GP & 98.470 & 0.7510 & \underline{0.8730} & \underline{91.418} & 55.181 & \textbf{0.9531} \\
EDBO+ & \underline{98.937} & 0.7510 & 0.8728 & 91.414 & 55.300 & \textbf{0.9531} \\
Random search & 96.027 & 0.7435 & 0.6746 & 74.048 & 53.590 & 0.9503 \\
\DrTabRow
\textbf{DrTab} & \textbf{98.946} & \textbf{0.7516} & \textbf{0.8737} & \textbf{91.435} & \textbf{55.566} & \textbf{0.9531} \\
\bottomrule
\end{resultgrid}
\caption{Ten-seed mean performance across six \emph{in silico} closed-loop reaction condition optimization benchmarks (32 initial observations, budget 80). Columns correspond to Olympus \texttt{suzuki\_edbo} (yield \% $\uparrow$), Summit \texttt{baumgartner\_yield\_cost} (yield/cost HV $\uparrow$), Summit SNAr (STY/E-factor HV $\uparrow$), Summit \texttt{reizman\_suzuki\_case1} (yield \% $\uparrow$), Olympus \texttt{buchwald\_a} (yield \% $\uparrow$), and Olympus \texttt{fullerenes} (combined mono-/bis-adduct mole fraction $\uparrow$). Best values per column are bolded (ties all bolded).}
\label{tab:bo-main}
\end{table}

Across ten additional initializations, DrTab again achieved higher mean Suzuki yield than both GP and TabICLv2. On Baumgartner, DrTab and GP achieved nearly identical mean hypervolumes.

\FloatBarrier
\twolinesubsection{Drug Discovery and Molecular Property Prediction}{(MoleculeNet / Uni-Mol)}\label{sec:ai4sci-mol}

\textbf{Domain challenge and how DrTab bridges it.} Molecular property prediction spans two sharply contrasting regimes: noisy, class-imbalanced, scaffold-shifted bioassay endpoints in drug discovery (e.g., BBBP, ClinTox, SIDER, MUV, often with only hundreds of labeled compounds per assay), and low-noise physical or quantum-chemical regression targets (e.g., aqueous solubility ESOL and atomization energy QM7) governed by 3D geometry and interatomic interactions. Specialized molecular graph networks and 3D pretrained models (such as D-MPNN, GEM, and Uni-Mol) require task-specific fine-tuning heads that easily overfit scarce bioassays or ignore tabular physicochemical descriptors, whereas a general frozen TFM cannot parse raw molecular graphs or 3D conformers directly. DrTab bridges general tabular reasoning with molecular structure by feeding compact physicochemical descriptors, fragment fingerprints, and frozen 3D molecular summaries (e.g., Uni-Mol tokens and structural descriptors) into a unified TFM interface, then relying on blinded diagnosis and evidence-paced revision to match adaptation effort to each endpoint's true signal-to-noise ratio: on low-noise physicochemical and quantum-chemical targets (ESOL, QM7) or well-structured endpoints, DrTab adapts aggressively and closes or reverses the gap to 3D-pretrained models, while on noisy scaffold-shifted bioassays (SIDER, ClinTox, MUV), consensus re-reading with full-context inference prevents the small-sample collapse of conventional validation-split fine-tuning.

We benchmark all 11 methods with complete coverage across all 14 MoleculeNet~\citep{wu2018moleculenet} tasks---eight classification datasets (678 endpoints predicted, 669 scorable; test ROC-AUC \% $\uparrow$, Table~\ref{tab:mol-cls}) and six regression datasets (RMSE $\downarrow$ for ESOL, FreeSolv, and Lipo; MAE $\downarrow$ for QM7, QM8, and QM9, Table~\ref{tab:mol-reg})---spanning Uni-Mol~\citep{zhou2023unimol}, molecular graph neural networks (D-MPNN~\citealp{yang2019dmpnn}, Attentive FP), pretrained molecular encoders (PretrainGNN, GROVER~\citealp{rong2020grover}, and GEM~\citealp{fang2022gem}), and locally evaluated tree models, TabICLv2, and DrTab.

\begin{table}[!htbp]
\centering
\normalsize
\begin{resultgrid}[1.24]{lrrrrrrrr}
\toprule
\textbf{Method} & \textbf{BBBP} & \textbf{BACE} & \textbf{ClinTox} & \textbf{Tox21} & \textbf{ToxCast} & \textbf{SIDER} & \textbf{HIV} & \textbf{MUV} \\
\midrule
D-MPNN & 71.0 & 80.9 & 90.6 & 75.9 & 65.5 & 57.0 & 77.1 & 78.6 \\
Attentive FP & 64.3 & 78.4 & 84.7 & 76.1 & 63.7 & 60.6 & 75.7 & 76.6 \\
PretrainGNN & 68.7 & 84.5 & 72.6 & 78.1 & 65.7 & 62.7 & 79.9 & 81.3 \\
GROVER\_base & 70.0 & 82.6 & 81.2 & 74.3 & 65.4 & 64.8 & 62.5 & 67.3 \\
GROVER\_large & 69.5 & 81.0 & 76.2 & 73.5 & 65.3 & 65.4 & 68.2 & 67.3 \\
GEM & 72.4 & 85.6 & 90.1 & 78.1 & \underline{69.2} & 67.2 & 80.6 & 81.7 \\
Uni-Mol & \underline{72.9} & \underline{85.7} & \underline{91.9} & \underline{79.6} & \textbf{69.6} & 65.9 & \textbf{80.8} & \underline{82.1} \\
\midrule
CatBoost & 69.1 & 79.8 & 87.5 & 76.8 & 64.2 & 64.5 & 75.0 & 68.6 \\
Random Forest & 69.2 & 76.9 & 76.8 & 76.8 & 63.7 & 66.2 & 72.6 & 64.4 \\
TabICLv2 & 72.1 & 79.3 & 87.7 & 78.6 & 67.3 & \underline{69.2} & 77.9 & 80.0 \\
\DrTabRow
\textbf{DrTab} & \textbf{74.9} & \textbf{86.3} & \textbf{92.9} & \textbf{80.3} & 68.9 & \textbf{70.1} & \underline{80.7} & \textbf{83.5} \\
\bottomrule
\end{resultgrid}
\caption{Test ROC-AUC (\% $\uparrow$) on eight MoleculeNet classification benchmarks across all 11 methods with complete coverage of the 14 MoleculeNet tasks (upper block: molecular domain baselines; lower block: locally evaluated tabular models). Best values per column are bolded.}
\label{tab:mol-cls}
\end{table}

\begin{table}[!htbp]
\centering
\normalsize
\begin{resultgrid}[1.24]{lrrrrrr}
\toprule
 & \multicolumn{3}{c}{\textbf{RMSE $\downarrow$}} & \multicolumn{3}{c}{\textbf{MAE $\downarrow$}} \\
\cmidrule(lr){2-4}\cmidrule(lr){5-7}
\textbf{Method} & \textbf{ESOL} & \textbf{FreeSolv} & \textbf{Lipo} & \textbf{QM7} & \textbf{QM8} & \textbf{QM9} \\
\midrule
D-MPNN & 1.050 & 2.082 & 0.683 & 103.5 & 0.0190 & 0.00814 \\
Attentive FP & 0.877 & 2.073 & 0.721 & 72.0 & 0.0179 & 0.00812 \\
PretrainGNN & 1.100 & 2.764 & 0.739 & 113.2 & 0.0200 & 0.00922 \\
GROVER\_base & 0.983 & 2.176 & 0.817 & 94.5 & 0.0218 & 0.00984 \\
GROVER\_large & 0.895 & 2.272 & 0.823 & 92.0 & 0.0224 & 0.00986 \\
GEM & 0.798 & 1.877 & 0.660 & 58.9 & 0.0171 & 0.00746 \\
Uni-Mol & \underline{0.788} & \textbf{1.480} & \textbf{0.603} & \underline{41.8} & \textbf{0.0156} & \textbf{0.00467} \\
\midrule
CatBoost & 0.889 & 2.551 & 0.741 & 68.6 & 0.0206 & 0.00997 \\
Random Forest & 1.110 & 2.855 & 0.829 & 81.2 & 0.0224 & 0.01162 \\
TabICLv2 & 0.850 & 1.963 & 0.697 & 109.0 & 0.0193 & 0.01003 \\
\DrTabRow
\textbf{DrTab} & \textbf{0.777} & \underline{1.540} & \underline{0.637} & \textbf{39.1} & \underline{0.0165} & \underline{0.00629} \\
\bottomrule
\end{resultgrid}
\caption{Six MoleculeNet regression benchmarks across the same 11 complete-coverage methods as Table~\ref{tab:mol-cls}. RMSE ($\downarrow$) for ESOL, FreeSolv, and Lipo; MAE ($\downarrow$) for QM7, QM8, and QM9. Units: $\log_{10}(\text{mol/L})$, kcal/mol, logD, kcal/mol, 12-endpoint benchmark mean, and Hartree, respectively. Best values per column are bolded.}
\label{tab:mol-reg}
\end{table}

\begin{figure}[!htbp]
\centering
\includegraphics[width=\linewidth]{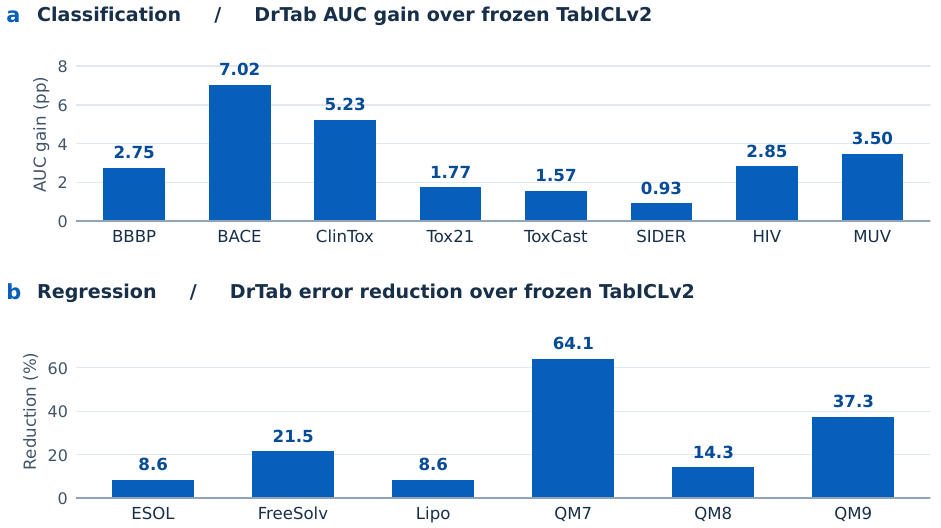}
\caption{DrTab relative to frozen TabICLv2 on MoleculeNet. (a) ROC-AUC gains in percentage points. (b) Relative reductions in RMSE for ESOL, FreeSolv and Lipo, and MAE for QM7, QM8 and QM9. Figure~\ref{fig:suite_ranks} compares methods across both task types.}
\label{fig:molecular_gain}
\end{figure}

\FloatBarrier
Among these 11 complete-coverage methods, DrTab ranks first in cross-task mean rank (Figure~\ref{fig:suite_ranks}). Relative to frozen TabICLv2, DrTab improves broadly across both bioactivity classification and physicochemical and quantum-chemical regression (Figure~\ref{fig:molecular_gain}), with the sharpest gains on BACE and QM7; it outperforms the 3D-pretrained Uni-Mol on six of the eight classification benchmarks (BBBP, BACE, ClinTox, Tox21, SIDER, and MUV) as well as ESOL and QM7 regression, while closing most of the remaining gap on multi-target quantum-chemical regression.

\subsection{Protein Engineering and Inorganic Crystalline Materials}\label{sec:ai4sci-bio-mat}

\textbf{Domain challenge and how DrTab bridges it.} Protein fitness extrapolation and inorganic crystal property prediction represent two stringent tests of structured scientific generalization. In protein engineering, the two FLIP benchmarks probe distinct biological phenotypes and extrapolation splits: GB1 measures binding of protein G's B1 domain to IgG-Fc, and under the official \texttt{two\_vs\_rest} split, training variants differ from the reference sequence at up to two of four designated sites (424 training sequences) while test variants carry substitutions at three or four sites; AAV measures capsid assembly and genome packaging, and under the official \texttt{two\_vs\_many} split, training sequences lie within Levenshtein edit distance at most two from the reference (accounting for insertions and deletions as well as substitutions) while test sequences have edit distance greater than two. Extrapolating from such low-mutation training support to thousands of higher-order variants governed by non-additive epistasis is intrinsically challenging. Among the official FLIP domain baselines, the ESM models (ESM-1b, ESM-2) use frozen protein language models to extract residue embeddings and train a downstream prediction head---where the choice of pooling strategy can affect performance across tasks and splits---whereas the FLIP CNN learns directly from one-hot encoded amino acid sequences. In inorganic crystalline materials (superconductivity $T_c$, experimental band gap, Matbench, and JARVIS), properties depend on periodic unit-cell geometry, local atomic coordination, and chemical stoichiometry across hundreds to thousands of crystals and compositions (from $\sim 600$ structures on JDFT2D and exfoliation energy to several thousand on refractive index, experimental band gap, and superconductivity), where crystal graph neural networks (CGCNN, MEGNet, SchNet, ALIGNN) struggle on small-data regimes while classical tree models fail to capture high-dimensional structural descriptors. DrTab bridges general TFMs to both domains through a unified representation-to-table interface: frozen ESM-2 sequence/site embeddings for proteins and CFID/elemental physical descriptors for crystals supply domain structure as compact tabular columns, while blinded diagnosis regulates adaptation depth---relying on full-context ICL where domain representations already saturate the sparse mutational support (GB1, AAV, JDFT2D) and triggering evidence-paced low-rank revision with consensus re-reading where smooth physical targets offer substantial residual correction room (superconductivity $T_c$, experimental band gap, refractive index, and exfoliation energy).

Table~\ref{tab:protein-flip} evaluates both FLIP tasks using Spearman's rank correlation ($\rho\uparrow$) between predicted and measured fitness (three-seed means) on GB1 (IgG-Fc binding, official \texttt{two\_vs\_rest} split) and AAV (capsid assembly and genome packaging, official \texttt{two\_vs\_many} split), alongside official FLIP domain baselines~\citep{dallago2021flip,mollon2025exploring} (frozen-representation heads on ESM-1b, \citealp{rives2021esm1b}, and ESM-2, \citealp{lin2023esm2}, plus the one-hot sequence CNN). Tables~\ref{tab:supercon} and~\ref{tab:expt-gap} report the two composition-driven inorganic material benchmarks separately: superconductivity $T_c$~\citep{hamidieh2018supercon} (composition-grouped 5-fold, RMSE/K $\downarrow$) and experimental band gap (Matbench official 5-fold, MAE/eV $\downarrow$, with official Matbench leaderboard baselines~\citealp{dunn2020benchmarking}: MODNet~\citealp{debreuck2021modnet}, CrabNet~\citealp{wang2021crabnet}, AMMExpress, and RF-SCM/Magpie). Table~\ref{tab:crystals} further partitions the three crystal-structure MAE ($\downarrow$) tasks by leaderboard into (a) Matbench (JDFT2D, refractive index) and (b) JARVIS-Leaderboard (exfoliation energy), comparing against the complete-coverage crystal-domain models on each board~\citep{dunn2020benchmarking,choudhary2024jarvis}---CGCNN~\citep{xie2018cgcnn}, MEGNet~\citep{chen2019megnet}, SchNet~\citep{schutt2018schnet}, ALIGNN~\citep{choudhary2021alignn}, CrabNet~\citep{wang2021crabnet}, and CFID~\citep{choudhary2018cfid}.

\begin{figure}[!htbp]
\centering
\includegraphics[width=\linewidth]{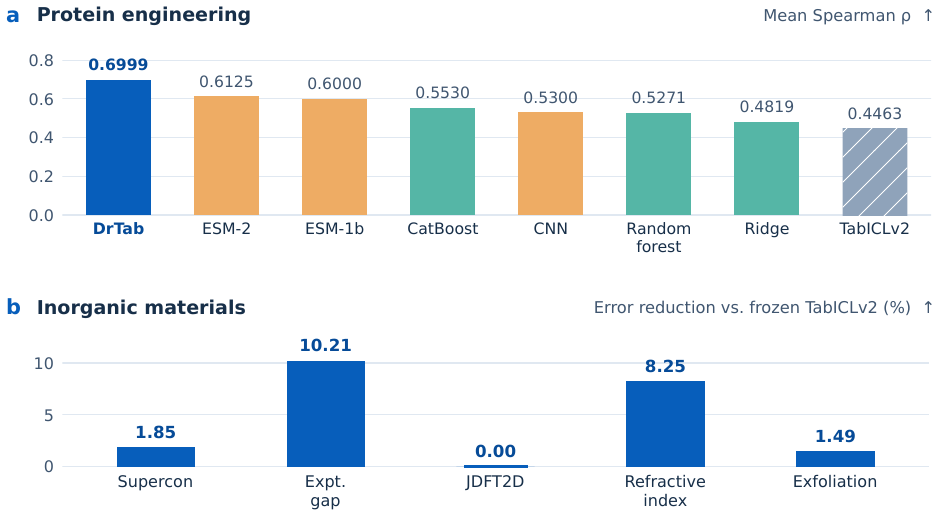}
\caption{(a) Mean Spearman correlation on GB1 and AAV for methods with results on both tasks. (b) DrTab error reductions relative to frozen TabICLv2 on five materials tasks, using RMSE for superconductivity and MAE elsewhere.}
\label{fig:bench_bio_mat}
\end{figure}

Figure~\ref{fig:bench_bio_mat} shows mean protein fitness correlations and error reductions over frozen TabICLv2 across all five materials tasks. In protein engineering, DrTab achieves the highest correlation on GB1 among all listed models in Table~\ref{tab:protein-flip} (surpassing ESM-1b, ESM-2 15B, CNN, frozen TabICLv2, and classical tabular baselines), and delivers the highest average rank correlation across GB1 and AAV while outperforming ESM-1b, ESM-2 650M, and all local tabular baselines on AAV. In materials prediction, DrTab attains the lowest overall error on both superconductivity $T_c$ and experimental band gap (Tables~\ref{tab:supercon} and~\ref{tab:expt-gap}, outperforming specialized materials models such as MODNet and CrabNet); across the Matbench and JARVIS crystal tasks in Table~\ref{tab:crystals}, DrTab achieves or ties the lowest MAE across the entire table on all three tasks, directly surpassing specialized crystal graph networks (CGCNN, MEGNet, SchNet, ALIGNN, CrabNet, and CFID) on JDFT2D, refractive index, and exfoliation energy.

\begin{table}[!htbp]
\centering
\small
\begin{resultgrid}[1.20]{lcccccccD}
\toprule
 & \multicolumn{3}{c}{\textbf{FLIP baselines}} & \multicolumn{5}{c}{\textbf{Tabular models}} \\
\cmidrule(lr){2-4}\cmidrule(lr){5-9}\addlinespace[2pt]
\textbf{Task} & \resulthead{ESM-1b}{per AA} & \resulthead{ESM-2}{15B / 650M} & \resulthead{CNN}{FLIP} & \textbf{TabICLv2} & \textbf{CatBoost} & \shortstack[c]{\textbf{Random}\\\textbf{Forest}} & \textbf{Ridge} & \textbf{DrTab} \\
\midrule
GB1 ($\rho\uparrow$) & 0.550 & \underline{0.635} & 0.320 & 0.526 & 0.576 & 0.506 & 0.588 & \textbf{0.733} \\
AAV ($\rho\uparrow$) & 0.650 & 0.590 & \textbf{0.740} & 0.366 & 0.530 & 0.548 & 0.375 & \underline{0.667} \\
\bottomrule
\end{resultgrid}
\caption{Spearman's $\rho$ on FLIP. GB1 measures IgG-Fc binding (\texttt{two\_vs\_rest}) and AAV measures capsid assembly and genome packaging (\texttt{two\_vs\_many}). We compare published baselines~\citep{dallago2021flip,mollon2025exploring} with three-seed means for the tabular models (20261012--20261014). ESM-2 uses 15B parameters (48 layers) on GB1 and 650M (33 layers) on AAV.}
\label{tab:protein-flip}
\end{table}

\begin{table}[!htbp]
\centering
\normalsize
\begin{resultgrid}[1.20]{lccccD}
\toprule
\textbf{Metric} & \textbf{TabICLv2} & \textbf{CatBoost} & \textbf{Random Forest} & \textbf{Ridge} & \textbf{DrTab} \\
\midrule
RMSE (K $\downarrow$) & \underline{9.004} & 10.425 & 9.892 & 17.123 & \textbf{8.837} \\
\bottomrule
\end{resultgrid}
\caption{Superconducting critical temperature $T_c$. We report mean RMSE over three seeds using five-fold cross-validation grouped by composition.}
\label{tab:supercon}
\end{table}

\begin{table}[!htbp]
\centering
\footnotesize
\begin{resultgrid}[1.27]{lccccccccD}
\toprule
 & \multicolumn{4}{c}{\textbf{Matbench baselines}} & \multicolumn{5}{c}{\textbf{Tabular models}} \\
\cmidrule(lr){2-5}\cmidrule(lr){6-10}\addlinespace[2pt]
\textbf{Metric} & \resulthead{MODNet}{v0.1.12} & \textbf{CrabNet} & \textbf{AMMExpress} & \resulthead{RF-SCM}{Magpie} & \textbf{TabICLv2} & \textbf{CatBoost} & \shortstack[c]{\textbf{Random}\\\textbf{Forest}} & \textbf{Ridge} & \textbf{DrTab} \\
\midrule
MAE (eV $\downarrow$) & \underline{0.3327} & 0.3463 & 0.4161 & 0.4461 & 0.3461 & 0.5791 & 0.5728 & 0.7997 & \textbf{0.3107} \\
\bottomrule
\end{resultgrid}
\caption{Experimental band gap on Matbench. We compare the published Matbench baselines~\citep{dunn2020benchmarking} with three-seed means for the tabular models on the official five folds.}
\label{tab:expt-gap}
\end{table}

\begin{table}[!htbp]
\centering
\normalsize
\begin{subtable}[t]{0.55\linewidth}
\centering
\begin{resultgrid}[1.12]{lrr}
\toprule
\textbf{Method} & \resulthead{JDFT2D}{(meV/atom)} & \resulthead{Refractive}{(unitless)} \\
\midrule
CGCNN & 49.244 & 0.5988 \\
MEGNet & 54.172 & 0.3391 \\
SchNet & \underline{42.664} & 0.3277 \\
ALIGNN & 43.424 & 0.3449 \\
CrabNet & 45.610 & \underline{0.3234} \\
\midrule
TabICLv2 & \textbf{34.269} & 0.3307 \\
CatBoost & 43.448 & 0.5133 \\
Random Forest & 49.178 & 0.4756 \\
\DrTabRow
\textbf{DrTab} & \textbf{34.269} & \textbf{0.3035} \\
\bottomrule
\end{resultgrid}
\caption{Matbench crystal tasks}
\end{subtable}%
\hfill%
\begin{subtable}[t]{0.40\linewidth}
\centering
\begin{resultgrid}[1.12]{lr}
\toprule
\textbf{Method} & \resulthead{Exfoliation}{(meV/atom)} \\
\midrule
CGCNN & 52.703 \\
MEGNet & 68.244 \\
SchNet & 48.303 \\
ALIGNN & 52.703 \\
CFID & 62.117 \\
\midrule
TabICLv2 & 42.671 \\
CatBoost & \underline{42.184} \\
Random Forest & 45.079 \\
\DrTabRow
\textbf{DrTab} & \textbf{42.034} \\
\bottomrule
\end{resultgrid}
\caption{JARVIS-Leaderboard crystal task}
\end{subtable}
\caption{MAE ($\downarrow$) on crystal property prediction tasks partitioned by official leaderboard: (a) Matbench~\citep{dunn2020benchmarking} and (b) JARVIS-Leaderboard~\citep{choudhary2024jarvis}. In each subtable, the upper block lists complete-coverage crystal-domain models for that board and the lower block lists locally evaluated tabular models. Best values per column are bolded (ties all bolded).}
\label{tab:crystals}
\end{table}

\clearpage
\section{Conclusion}\label{sec:conclusion}

This work systematically studies whether a pretrained tabular foundation model can be adapted reliably at task time using only the current training table, and when it should adapt or abstain. Theoretical and empirical analyses together reveal a judging dilemma in in-context learning: conventional held-out validation protects unbiasedness at the expense of context and amplifies single-fold variance, whereas abandoning the held-out set and relying directly on training-table self-assessment triggers query--context interference, under which the same label noise acts in opposite directions in its two roles, so that gradient energy is overestimated and cross-fold agreement underestimated. Based on the principle of separating the update that is guided from the judgement of that update, we analyse DrTab, a mechanism of symmetric blinded assessment and consensus re-reading, and establish near-optimality of the stopping point as well as a lower bound on the full-context deployment improvement. Observations across 94 general benchmark datasets, five heterogeneous TFM backbones (TabICLv2, LimiX-2M, TabPFN-v2, TabFM, and TabSwift), 52 distribution-shifted scientific boundary tasks, and 39 cross-domain industrial and scientific applications show that task-time adaptation is not a universal gain but concentrates on tasks whose target offers genuine learnable structure beyond the frozen prior; the blinded evidence score identifies this split before and during fine-tuning, delivers consistent improvements across all five backbones without modifying pretrained weights, and, with a calibrated threshold, avoids indiscriminate adaptation under distribution shift.

Future work will extend DrTab to a broader spectrum of scientific and engineering modalities, deeply integrating task-time blinded diagnosis with multimodal representations---such as 3D molecular conformations, crystal structures, biological sequences, and experimental time series---to enable autonomous, reliable task-time adaptation across multimodal scientific discovery and industrial decision-making loops.

\section*{Authorship and Contributions}
\addcontentsline{toc}{section}{Authorship and Contributions}
\label{sec:authors}
\begingroup
\setlength{\parindent}{0pt}
\setlength{\parskip}{0pt}
\setlength{\tabcolsep}{0pt}
\setstretch{1}
\renewcommand{\arraystretch}{1.18}
{\large\bfseries DP Technology\par}
\authorrole{Core Contributors}{%
  Boxiao Wang & Yutang Ge &}
\authorrole{Research Contributors}{%
  Shuo Ma & Yuchuan Chen & Yu Zeng\\[.34em]
  Si'an Chen & Hanzheng Li & Yaning Cui\\[.34em]
  Zheng Zhang & Ping Zhang & Yuanwang Zhang\\[.34em]
  Changhao Nai & Xueqing Chen & Jiarun Liu\\[.34em]
  Xiaohong Ji & Shangqian Chen & Peng Jin\\[.34em]
  Jiankun Wang & Tianci Yangfeng &}
\authorrole{Project Leads}{%
  Guojiang Zhao & Hongshuai Wang & Kai Li}
\authorrole{Project Management}{%
  Weinan E & Linfeng Zhang & Zhifeng Gao}
\endgroup

\clearpage
\appendix
\section{Theoretical Proofs}\label{app:proofs}

\subsection{Proof of Lemma~\ref{lem:bias-variance}}\label{app:proof-bias-var}

\begin{proof}
In the linear-readout setting, for any partition $(C,Q)$ with $C\cap Q=\emptyset$ and $y=f+\varepsilon$ ($\mathbb{E}[\varepsilon]=0$, $\Cov(\varepsilon)=\sigma^2 I$),
\[
y_Q - A_{Q,C}(\phi) y_C = \big(f_Q - A_{Q,C}(\phi) f_C\big) + \varepsilon_Q - A_{Q,C}(\phi)\varepsilon_C = b_{Q,C}(\phi) + \varepsilon_Q - A_{Q,C}(\phi)\varepsilon_C.
\]
Since $C\cap Q=\emptyset$, $\varepsilon_Q$ and $\varepsilon_C$ are independent zero-mean vectors and $A_{Q,C}(\phi)$ does not depend on the labels. Taking expectation over $\varepsilon$ conditional on $(C,Q)$ eliminates all linear and cross terms:
\[
\begin{aligned}
\mathbb{E}_\varepsilon\Big[\frac{1}{2|Q|}\lVert y_Q - A_{Q,C}(\phi) y_C\rVert^2\Big]
&= \frac{1}{2|Q|}\Big(\lVert b_{Q,C}(\phi)\rVert^2 + \sigma^2|Q| + \sigma^2\lVert A_{Q,C}(\phi)\rVert_F^2\Big) \\
&= \frac{1}{2|Q|}\Big(\lVert b_{Q,C}(\phi)\rVert^2 + \sigma^2\lVert A_{Q,C}(\phi)\rVert_F^2\Big) + \frac{\sigma^2}{2}.
\end{aligned}
\]
Averaging over $(C,Q)\sim\mathcal{Q}_S$ (which does not depend on the labels) yields the first identity.

For the $K$-fold split with $|S|=N$ and stacked matrix $A(\phi)$ whose diagonal and within-fold blocks $P_k\times P_k$ vanish, $\hat J_K(\phi;S)=\frac{1}{2N}\lVert(I-A)y\rVert^2$ and $\mathbb{E}_\varepsilon[\hat J_K]=\frac{1}{2N}\lVert b\rVert^2 + \frac{\sigma^2}{2N}\lVert A\rVert_F^2 + \frac{\sigma^2}{2}$. Differentiating along any parameter direction $u$ (writing $\dot A_u=\partial_u A$ and noting $\operatorname{tr}(\dot A_u)=0$ since the diagonal of $\dot A_u$ is zero) gives
\[
\mathbb{E}_\varepsilon[\partial_u \hat J_K]
= \mathbb{E}_\varepsilon\Big[-\frac{1}{N}y^\top (I-A)^\top \dot A_u y\Big]
= -\frac{1}{N}f^\top (I-A)^\top \dot A_u f + \frac{\sigma^2}{N}\operatorname{tr}(A^\top \dot A_u)
= \partial_u\Big[\frac{1}{2N}\lVert b\rVert^2 + \frac{\sigma^2}{2N}\lVert A\rVert_F^2\Big]. \qedhere
\]
\end{proof}

\subsection{Proof of Proposition~\ref{prop:interference} and Out-of-Fold Mean Smoother Example}\label{app:proof-interference}

\begin{proof}
We use the standard covariance identity for quadratic forms of a Gaussian vector $y=f+\varepsilon$ with $\varepsilon\sim\mathcal{N}(0,\sigma^2 I)$: for any real $N\times N$ matrices $M_1, M_2$,
\[
\Cov(y^\top M_1 y,\; y^\top M_2 y)
= \sigma^2\big[(M_1+M_1^\top)f\big]^\top\big[(M_2+M_2^\top)f\big] + 2\sigma^4\operatorname{tr}\big(\sym(M_1)\sym(M_2)\big),
\]
where $\sym(M)=\tfrac12(M+M^\top)$, because the linear-in-$\varepsilon$ term $\varepsilon^\top(M+M^\top)f$ and the quadratic term $\varepsilon^\top M\varepsilon$ are uncorrelated by symmetry of odd Gaussian moments.

\emph{Part (i).} Writing $\partial_u\hat J_K = -\frac{1}{N}y^\top M_u y$ with $M_u=(I-A)^\top \dot A_u$ and $\psi_u=\dot A_u f$, we have
\[
c_u = (M_u + M_u^\top) f = (I-A^\top)\dot A_u f + \dot A_u^\top (I-A)f = (I-A^\top)\psi_u + \dot A_u^\top b.
\]
Setting $M_1=M_2=M_u$ in the quadratic-form covariance identity gives $\operatorname{Var}(\partial_u\hat J_K) = \frac{\sigma^2}{N^2}\lVert c_u\rVert^2 + \frac{2\sigma^4}{N^2}\lVert\sym(M_u)\rVert_F^2$, and adding $h_u^2=(\mathbb{E}[\partial_u\hat J_K])^2$ establishes (i).

\emph{Part (ii).} For each fold $k$, let $G_k = N_k \bar g_{k,u} = \sum_{i\in P_k} g_{i,u} = -y^\top M_u^{(k)} y$, where $M_u^{(k)}=(I-A)^\top \Pi_k \dot A_u$. Applying the covariance identity to $M_u^{(k)}$ and $M_u^{(k')}$ for $k\neq k'$ yields
\[
N_k N_{k'} \Cov(\bar g_{k,u}, \bar g_{k',u})
= \Cov(G_k, G_{k'})
= \sigma^2 c_u^{(k)}\cdot c_u^{(k')} + 2\sigma^4\big\langle \sym(M_u^{(k)}),\,\sym(M_u^{(k')})\big\rangle_F,
\]
where the exact $O(\sigma^4)$ term summed over $k\neq k'$ is $2\sigma^4\sum_{k\neq k'}\langle\sym(M_u^{(k)}),\sym(M_u^{(k')})\rangle_F$ and
\[
c_u^{(k)} = \big(M_u^{(k)} + (M_u^{(k)})^\top\big)f = (I-A^\top)\Pi_k \psi_u + \dot A_u^\top \Pi_k b = \Pi_k\psi_u + d_u^{(k)},
\qquad d_u^{(k)} = -A^\top \Pi_k\psi_u + \dot A_u^\top \Pi_k b.
\]
Because the within-fold blocks of $A$ and $\dot A_u$ are zero, $\Pi_k\psi_u$ is supported on $P_k$ while $d_u^{(k)}$ vanishes on $P_k$. Hence $(\Pi_k\psi_u)\cdot(\Pi_{k'}\psi_u)=0$ for $k\neq k'$, and writing $d_u=\sum_k d_u^{(k)}=-A^\top\psi_u+\dot A_u^\top b$ gives $\sum_{k'\neq k}(\Pi_k\psi_u)\cdot d_u^{(k')}=(\Pi_k\psi_u)\cdot d_u$. Summing over all $k\neq k'$ produces
\[
\sum_{k\neq k'} c_u^{(k)}\cdot c_u^{(k')}
= 2\,\psi_u\cdot d_u + \sum_{k\neq k'} d_u^{(k)}\cdot d_u^{(k')}
= -2\,\psi_u^\top A\psi_u + 2\,b^\top\dot A_u\psi_u + \sum_{k\neq k'} d_u^{(k)}\cdot d_u^{(k')},
\]
completing the proof of (ii).

\emph{Out-of-fold mean smoother example.} Let all $K$ folds have equal size $N/K$, let $A_{ij}=\frac{1}{N-N/K}$ whenever $j$ and $i$ lie in different folds ($0$ otherwise), let $f$ be a constant vector (so $b=0$), and take the scaling direction $A(t)=(1+t)A$ (so $\psi_u=Af=f$). Then $A^\top\psi_u=\psi_u$, $c_u=0$, and $d_u^{(k)}=-\frac{1}{K-1}(I-\Pi_k)\psi_u$. For any $k\neq k'$, $d_u^{(k)}\cdot d_u^{(k')}=\frac{K-2}{K(K-1)^2}\lVert\psi_u\rVert^2$. Summing over all $K(K-1)$ ordered pairs $k\neq k'$ yields
\[
\sum_{k\neq k'} c_u^{(k)}\cdot c_u^{(k')}
= -2\lVert\psi_u\rVert^2 + \frac{K-2}{K-1}\lVert\psi_u\rVert^2
= -\frac{K}{K-1}\lVert\psi_u\rVert^2,
\]
so the $\sigma^2$ term of the cross-fold covariance equals $-\frac{K}{K-1}\sigma^2\lVert\psi_u\rVert^2 < 0$.
\end{proof}

\subsection{Proof of Proposition~\ref{prop:unbiased}}\label{app:proof-unbiased}

\begin{proof}
Fix any fold $k\in\{1,\ldots,K\}$ and condition on the visible subset $C_k = D\setminus P_k$ (and the data-independent optimization randomness). By construction, the candidate direction $d_k$ and every trajectory state $\phi_k(t)$ are measurable functions of $C_k$ alone, so they are deterministic given $C_k$. Because the partition is independent of the observations and the rows of $D$ are i.i.d.\ draws from $\mathcal{P}$, each held-out row $(x_i,y_i)$ with $i\in P_k$ is an independent draw from $\mathcal{P}$ conditional on $C_k$. Therefore, for any fixed step $t$,
\[
\mathbb{E}[\Delta_i(t)\mid C_k]
= \mathbb{E}_{(x,y)\sim\mathcal{P}}\big[\ell(p_{\phi_0}(\cdot\mid x,C_k),y) - \ell(p_{\phi_k(t)}(\cdot\mid x,C_k),y)\mid C_k\big]
= R_{C_k}(\phi_0) - R_{C_k}(\phi_k(t)).
\]
Similarly, when differentiation and expectation commute at $\phi_0$,
\[
\mathbb{E}[s_i\mid C_k]
= -\mathbb{E}_{(x,y)\sim\mathcal{P}}\big[\nabla_\phi\ell(p_{\phi_0}(\cdot\mid x,C_k),y)\mid C_k\big]^\top d_k
= -\nabla_\phi R_{C_k}(\phi_0)^\top d_k. \qedhere
\]
\end{proof}

\begingroup
\setlength{\abovedisplayskip}{6pt plus 2pt minus 2pt}
\setlength{\belowdisplayskip}{6pt plus 2pt minus 2pt}
\subsection{Proofs of Proposition~\ref{prop:consensus}, Theorems~\ref{thm:improvement}--\ref{thm:near-optimal}, and Corollary~\ref{cor:false-adoption}}\label{app:proof-theorems}

\begin{proof}[Proof of Proposition~\ref{prop:consensus}]
For any test pair $(x,y)$ and weights $\sum_{k=1}^K \omega_k = 1$ with $\omega_k\ge 0$, convexity of $\ell(\cdot, y)$ in its first argument and Jensen's inequality give
\[
\ell\Big(\sum_{k=1}^K \omega_k p_{\phi_k}(\cdot\mid x,D),\, y\Big)
\le \sum_{k=1}^K \omega_k \ell\big(p_{\phi_k}(\cdot\mid x,D),\, y\big).
\]
Taking expectation over $(x,y)\sim\mathcal{P}$ conditional on $D$ yields $R_D(\bar p)\le \sum_{k=1}^K \omega_k R_D(\phi_k)$.
\end{proof}

\begin{proof}[Proof of Theorem~\ref{thm:improvement} and Theorem~\ref{thm:near-optimal}]
Write $N_k = |P_k|$ and $\omega_k = N_k / N$.

\emph{Concentration on candidate steps.} Fix a fold $k$ and a prespecified candidate step $t\in\{1,\ldots,T_{\max}\}$. Conditional on $C_k$, the variables $\{\Delta_i(t)\}_{i\in P_k}$ are i.i.d.\ with mean $G_k(t)=R_{C_k}(\phi_0)-R_{C_k}(\phi_k(t))$ (Proposition~\ref{prop:unbiased}) and lie in $[-B,B]$. By Hoeffding's inequality, for $\delta\in(0,1)$,
\[
\Pr\bigg\{\Big|\frac{1}{N_k}\sum_{i\in P_k}\Delta_i(t) - G_k(t)\Big| > B\sqrt{\frac{2\log(2KT_{\max}/\delta)}{N_k}} \;\Big|\; C_k\bigg\} \le \frac{\delta}{KT_{\max}}.
\]
Taking expectation over $C_k$ removes the conditioning, and applying a union bound over all $KT_{\max}$ fold--step pairs gives an event $\mathcal{E}$ of probability at least $1-\delta$ on which, simultaneously for every $t\in\{1,\ldots,T_{\max}\}$,
\[
\begin{aligned}
|V(t)-G(t)|
&\le \sum_{k=1}^K \omega_k \Big|\frac{1}{N_k}\sum_{i\in P_k}\Delta_i(t) - G_k(t)\Big|
\\&\le \frac{B}{N}\sqrt{2\log\frac{2KT_{\max}}{\delta}}\sum_{k=1}^K\sqrt{N_k}
\le B\sqrt{\frac{2K\log(2KT_{\max}/\delta)}{N}} = \varepsilon,
\end{aligned}
\]
where the last inequality uses Cauchy--Schwarz: $\sum_{k=1}^K\sqrt{N_k}\le \sqrt{K\sum_{k=1}^K N_k}=\sqrt{KN}$.

\emph{Theorem~\ref{thm:near-optimal} (near-optimality of $t^\star$).} On $\mathcal{E}$, letting $t_{\mathrm{opt}}\in\argmax_{t\le T_{\mathrm{eval}}} G(t)$ and using $V(t^\star)\ge V(t_{\mathrm{opt}})$,
\[
G(t^\star) \ge V(t^\star) - \varepsilon \ge V(t_{\mathrm{opt}}) - \varepsilon \ge G(t_{\mathrm{opt}}) - 2\varepsilon.
\]

\emph{Theorem~\ref{thm:improvement}(ii) (full-trajectory deployment improvement).} When the reversion branch is taken, $\bar p = p_{\phi_0}$ and $R_D(\phi_0)-R_D(\bar p)=0$. When the adaptation at $t^\star$ is adopted, on $\mathcal{E}$ we apply Proposition~\ref{prop:consensus} and the context-stability condition $R_D(\phi_0)-R_D(\phi_k(t^\star))\ge R_{C_k}(\phi_0)-R_{C_k}(\phi_k(t^\star))-\xi_K$:
\[
\begin{aligned}
R_D(\phi_0) - R_D(\bar p)
&\ge \sum_{k=1}^K \omega_k\big[R_D(\phi_0) - R_D(\phi_k(t^\star))\big]
\\&\ge \sum_{k=1}^K \omega_k\big[R_{C_k}(\phi_0) - R_{C_k}(\phi_k(t^\star))\big] - \xi_K
\\&= G(t^\star) - \xi_K
\ge V(t^\star) - \varepsilon - \xi_K.
\end{aligned}
\]
Combining both branches yields $R_D(\phi_0)-R_D(\bar p)\ge \max\{0,\, V(t^\star)-\varepsilon-\xi_K\}$ (with equality to $0$ on reversion).

\emph{Theorem~\ref{thm:improvement}(i) (pre-update local improvement).} Applying the same per-fold Hoeffding and Cauchy--Schwarz argument to $\{s_i\}_{i\in P_k}\subset[-B_0,B_0]$ over the $K$ folds gives an event of probability at least $1-\delta$ on which $S_{\mathrm{hon}} - \varepsilon_0 \le G_0 = \sum_{k=1}^K \omega_k(-\nabla_\phi R_{C_k}(\phi_0)^\top d_k)$, where $\varepsilon_0 = B_0\sqrt{2K\log(2K/\delta)/N}$. By local $L$-smoothness of each $R_{C_k}$ around $\phi_0$ and $\lVert d_k\rVert=1$, setting $\eta=(S_{\mathrm{hon}}-\varepsilon_0)_+/L$ and $\phi_k^{(1)}=\phi_0+\eta d_k$ gives
\[
\sum_{k=1}^K \omega_k\big[R_{C_k}(\phi_0)-R_{C_k}(\phi_k^{(1)})\big]
\ge \eta G_0 - \frac{L}{2}\eta^2
\ge \frac{(S_{\mathrm{hon}}-\varepsilon_0)_+^2}{2L}
\]
(both when $S_{\mathrm{hon}}-\varepsilon_0\le 0$, where $\eta=0$, and when $S_{\mathrm{hon}}-\varepsilon_0>0$, where $G_0\ge S_{\mathrm{hon}}-\varepsilon_0$). Applying context stability and Proposition~\ref{prop:consensus} then yields $R_D(\phi_0)-R_D(\bar p^{(1)})\ge \frac{(S_{\mathrm{hon}}-\varepsilon_0)_+^2}{2L}-\xi_K$.
\end{proof}

\begin{proof}[Proof of Corollary~\ref{cor:false-adoption}]
Under the null hypothesis that no candidate step improves true risk, the conservative rule adopts an update only if $\max_{1\le t\le T_{\max}} z(t) \ge \tau$. By a union bound over the $T_{\max}$ candidate steps and the assumed marginal tail bound $\Pr\{z(t)\ge\tau\}\le 1-\Phi(\tau)+o(1)$,
\[
\Pr\Big\{\max_{1\le t\le T_{\max}} z(t)\ge\tau\Big\}
\le \sum_{t=1}^{T_{\max}} \Pr\{z(t)\ge\tau\}
\le T_{\max}\big(1-\Phi(\tau)\big) + o(1). \qedhere
\]
\end{proof}

\endgroup
\section{Ablation Study: Dissecting Each Design Element (Q3)}\label{sec:q3}

\subsection{Core Component Ablations Across All Five Backbones on All 94 Datasets}\label{sec:abl-multibk}

\begin{figure}[!htbp]
\centering
\includegraphics[width=\linewidth]{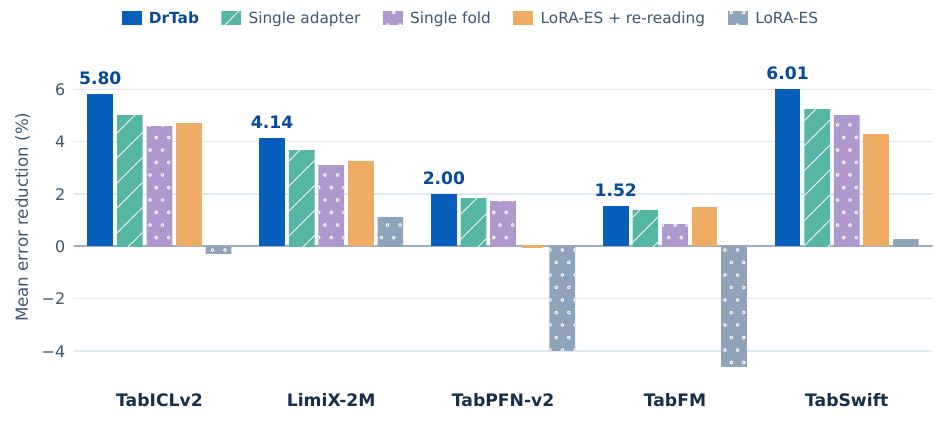}
\caption{Mean error reduction relative to each frozen backbone on 94 datasets. DrTab leads each group of fine-tuning baselines and core ablations in Table~\ref{tab:multibk_abl}.}
\label{fig:bench_backbones}
\end{figure}

\textbf{Both the hold-out cost and the ablation hierarchy replicate across all five backbones on all 94 datasets.} Table~\ref{tab:multibk_abl} and Figure~\ref{fig:bench_backbones} evaluate matched fine-tuning baselines (LoRA-ES and LoRA-ES + re-reading) alongside core mechanism ablations (single-fold blinded assessment and single-adapter deployment without consensus re-reading) across all five backbones on the full 94-dataset benchmark. On every single backbone, the complete DrTab mechanism ranks first across all four evaluation criteria---macro-average error reduction, mean rank, within-backbone pairwise win rate, and top-1 share. Three consistent patterns stand out: (i) holding out 20\% of the table without re-reading (LoRA-ES) trails heavily on every backbone and turns negative overall on TabPFN-v2 and TabFM; (ii) restoring context at inference (LoRA-ES + re-reading) recovers positive gains, yet remains behind DrTab across all five architectures; and (iii) removing either full-table blinded coverage or consensus averaging consistently degrades overall gain, win rate, and mean rank. Moreover, stripping away learning-rate warm-up and view rotation leaves five-backbone performance virtually unchanged, confirming that the improvements stem from blinded diagnosis and consensus re-reading rather than training-schedule tricks.

\begin{table}[!htbp]
\centering
\small
\begin{resultgrid}[1.06]{llrrrr}
\toprule
\textbf{Backbone} & \textbf{Method / Variant} & \textbf{Overall $\uparrow$} & \textbf{Rank $\downarrow$} & \textbf{Win Rate $\uparrow$} & \textbf{Top-1 $\uparrow$} \\
\midrule
\multirow{5}{*}{TabICLv2}
 & LoRA-ES & $-0.28\%$ & 4.33 & 16.8\% & 7.4\% \\
 & LoRA-ES + re-reading & $+4.70\%$ & \underline{2.87} & \underline{53.2\%} & 17.0\% \\
 & Single-fold blinded & $+4.59\%$ & 3.00 & 50.0\% & \underline{20.2\%} \\
 & No consensus (single adapter) & \underline{$+4.99\%$} & 3.03 & 49.3\% & 5.3\% \\
\DrTabRow
 & \textbf{DrTab} & $\mathbf{+5.80\%}$ & $\mathbf{1.77}$ & $\mathbf{80.7\%}$ & $\mathbf{53.2\%}$ \\
\midrule
\multirow{5}{*}{LimiX-2M}
 & LoRA-ES & $+1.09\%$ & 3.59 & 35.4\% & \underline{24.5\%} \\
 & LoRA-ES + re-reading & $+3.25\%$ & 3.23 & 44.1\% & 16.0\% \\
 & Single-fold blinded & $+3.09\%$ & 3.22 & 44.4\% & 14.9\% \\
 & No consensus (single adapter) & \underline{$+3.65\%$} & \underline{2.81} & \underline{54.7\%} & 21.3\% \\
\DrTabRow
 & \textbf{DrTab} & $\mathbf{+4.14\%}$ & $\mathbf{2.14}$ & $\mathbf{71.4\%}$ & $\mathbf{44.7\%}$ \\
\midrule
\multirow{5}{*}{TabPFN-v2}
 & LoRA-ES & $-3.98\%$ & 3.55 & 36.2\% & \underline{28.7\%} \\
 & LoRA-ES + re-reading & $+0.00\%$ & 2.90 & 52.4\% & 21.3\% \\
 & Single-fold blinded & $+1.71\%$ & \underline{2.87} & \underline{53.2\%} & 14.9\% \\
 & No consensus (single adapter) & \underline{$+1.83\%$} & 3.12 & 47.1\% & 18.1\% \\
\DrTabRow
 & \textbf{DrTab} & $\mathbf{+2.00\%}$ & $\mathbf{2.55}$ & $\mathbf{61.2\%}$ & $\mathbf{36.2\%}$ \\
\midrule
\multirow{5}{*}{TabFM}
 & LoRA-ES & $-4.60\%$ & 4.02 & 24.5\% & 20.2\% \\
 & LoRA-ES + re-reading & \underline{$+1.48\%$} & \underline{2.69} & \underline{57.8\%} & \underline{21.3\%} \\
 & Single-fold blinded & $+0.82\%$ & 2.95 & 51.3\% & \underline{21.3\%} \\
 & No consensus (single adapter) & $+1.35\%$ & 3.12 & 47.1\% & 3.2\% \\
\DrTabRow
 & \textbf{DrTab} & $\mathbf{+1.52\%}$ & $\mathbf{2.22}$ & $\mathbf{69.3\%}$ & $\mathbf{37.2\%}$ \\
\midrule
\multirow{5}{*}{TabSwift}
 & LoRA-ES & $+0.24\%$ & 4.38 & 15.4\% & 4.3\% \\
 & LoRA-ES + re-reading & $+4.27\%$ & 3.09 & 47.9\% & 16.0\% \\
 & Single-fold blinded & $+5.00\%$ & \underline{2.54} & \underline{61.4\%} & 27.7\% \\
 & No consensus (single adapter) & \underline{$+5.24\%$} & 2.74 & 56.4\% & \underline{29.8\%} \\
\DrTabRow
 & \textbf{DrTab} & $\mathbf{+6.01\%}$ & $\mathbf{2.24}$ & $\mathbf{68.9\%}$ & $\mathbf{35.1\%}$ \\
\bottomrule
\end{resultgrid}
\caption{Matched fine-tuning baselines and core component ablations across all five TFM backbones on all 94 datasets. ``Overall'' is the macro-average error improvement over the frozen backbone ($\uparrow$), ``Rank'' is the mean rank across the five variants within each backbone ($\downarrow$), ``Win Rate'' is the mean pairwise win rate against the other four variants within the same backbone (ties split $50/50$, $\uparrow$), and ``Top-1'' is the share of the 94 datasets on which the variant attains the best (or tied-best) error ($\uparrow$). Boldface marks the best value in each column within each backbone.}
\label{tab:multibk_abl}
\end{table}

\FloatBarrier
\subsection{One-at-a-Time Design Ablations Across All 94 Datasets by Task Type}\label{sec:abl-59}

\begin{table}[!htbp]
\centering
\small
\begin{resultgrid}[1.16]{lrrrr}
\toprule
\textbf{Variant} & \textbf{Binary} & \textbf{Multiclass} & \textbf{Regression} & \textbf{All 94 Datasets} \\
\midrule
Blinded assessment on a single fold only & $+0.61\%$ & \underline{$+11.38\%$} & $+6.09\%$ & $+4.67\%$ \\
No consensus re-reading (single adapter) & \underline{$+1.46\%$} & $+10.96\%$ & $+6.82\%$ & $+5.31\%$ \\
Conservative rule ($z\geq2.5$) & $+1.04\%$ & $+11.19\%$ & \underline{$+7.13\%$} & \underline{$+5.34\%$} \\
\DrTabRow
\textbf{DrTab (Full)} & $\mathbf{+1.81\%}$ & $\mathbf{+11.85\%}$ & $\mathbf{+7.21\%}$ & $\mathbf{+5.74\%}$ \\
\bottomrule
\end{resultgrid}
\caption{One-at-a-time core component ablations across all 94 datasets broken down by task type (TabICLv2; macro-average relative error reduction over the frozen backbone, $\uparrow$). Boldface marks the best value in each column.}
\label{tab:ablation}
\end{table}

\textbf{Full DrTab strictly outperforms every ablated variant across all three task types and overall.} Table~\ref{tab:ablation} dissects the contribution of each core component across all 94 datasets on TabICLv2: (i) \textbf{full-table blinded coverage} is the primary driver of accuracy---reducing blinded assessment to a single fold lowers average gains across binary classification, multiclass classification, and regression simultaneously while worsening worst-case regression performance from $-4.2\%$ to $-9.7\%$, directly reflecting the stability cost of Section~\ref{sec:holdout-cost} (requirement R3); (ii) \textbf{consensus re-reading} improves every task type and curbs tail variance---replacing multi-fold consensus with a single full-table adapter underperforms full DrTab across all columns and widens worst-case regression error to $-8.7\%$; and (iii) the \textbf{conservative rule} ($z\geq2.5$) preserves nearly all aggregate gain while offering a clean, reliable risk-control knob for high-risk or distribution-shifted deployments. Supplementary comparisons on non-adopted design alternatives (parametric bootstrap debiasing, full-parameter fine-tuning, and rollback-and-decay schedules) are summarized in Appendix~\ref{app:variants}.

\clearpage
\section{Instantiation, Backbone Integration, and Runtime Summary}\label{sec:instantiation}

The table below summarizes the DrTab configuration shared across tasks and backbones; \hyperlink{alg:drtab}{Algorithm~1} gives the order in which these settings are used in updating, blinded assessment and deployment.

\begingroup
\small
\setstretch{1}
\renewcommand{\arraystretch}{1.08}
\noindent\begin{tabularx}{\linewidth}{@{}>{\raggedright\arraybackslash}p{.24\linewidth} X@{}}
\toprule
\textbf{Component} & \textbf{Experimental setting} \\
\midrule
Outer blinded folds & $K=4$. Each trajectory holds out one fold for judging; its visible subset $C_k$ retains about $75\%$ of the training rows. \\
\addlinespace[3pt]
Inner episodic split & When $|C_k|\leq3000$, gradients are computed with the $K$-fold episodic objective of Section~\ref{sec:episodic}, where these folds are used only for training inside $C_k$. Larger $C_k$ use random splits to draw contexts and queries. This rule defines $\mathcal{Q}_{C_k}$ in~\eqref{eq:episodic}. \\
\addlinespace[3pt]
Adapter & LoRA of rank 8, attached to the query, value and output projections of the in-context attention layers. TabICLv2 has 12 such layers, adding about 246K parameters ($<1\%$ of total); TabSwift has 24 such layers. Zero-increment initialization ensures that step $t=0$ coincides with the frozen backbone. \\
\addlinespace[3pt]
Loss & Cross-entropy for classification; the backbone's native loss for regression (squared error for point-prediction heads such as TabSwift). \\
\addlinespace[3pt]
Optimization and early stopping & Adam with learning-rate parameter $0.002$, at most 150 steps, early-stopping patience of 10 steps. \\
\addlinespace[3pt]
Blinded and deployment contexts & Blinded assessment reads the corresponding $C_k$; consensus re-reading reads the full table $D$. Neither stage caps the number of context rows. \\
\bottomrule
\end{tabularx}
\endgroup

The full configuration additionally enables learning-rate warm-up and view rotation to stabilize large-table optimization; as shown in Appendix~\ref{sec:q3}, DrTab's core gains arise from blinded isolation, full-table coverage, and consensus re-reading themselves.

\subsection{Runtime and Memory Profile}\label{app:runtime}

On a single 80\,GB GPU, maintaining $K=4$ rank-8 LoRA adapters in parallel yields median task-time adaptation times of 50\,s ($\le 3\text{K}$ rows), 297\,s ($3\text{K}\text{--}30\text{K}$ rows), and 1{,}215\,s ($>30\text{K}$ rows), compared against 61\,s, 419\,s, and 5{,}216\,s for the matched five-value learning-rate search (LoRA-ES) and 7\,s, 28\,s, and 143\,s for official full-parameter fine-tuning (which runs out of memory on 5 wide or large tables). Because the LoRA adapters modify less than $1\%$ of backbone parameters and leave upstream column/row encodings untouched, peak memory stays close to frozen inference; consensus deployment evaluates four adapted passes and takes approximately $4\times$ frozen inference latency.

\subsection{Non-Adopted Variants}\label{app:variants}

During method design, three natural alternatives were evaluated and rejected on the design subset: (i) \textbf{parametric bootstrap debiasing} of in-table gradient statistics (resampling all labels from the model's cross-fitted predictions and recomputing gradients), which failed to recover a reliable signal (AUROC $0.60$ vs.\ $0.85$ for blinded assessment) because the frozen predictive distribution is not a fixed point of label resampling; (ii) \textbf{full-parameter fine-tuning} inside the same blinded loop, which matched LoRA accuracy at roughly $3\times$ adaptation cost and higher memory footprint; and (iii) \textbf{rollback-and-decay} step-size schedules (rolling back and halving the learning rate whenever $V(t)$ decreases), which terminated prematurely before crossing transient plateaus.

\end{document}